\pdftrailerid{}
\documentclass{filvenpreprint}

\usepackage{cite}
\usepackage{amsmath,amssymb,amsfonts}
\usepackage{graphicx}
\usepackage{textcomp}
\usepackage{bm}
\makeatletter
\AtBeginDocument{\DeclareMathVersion{bold}
\SetSymbolFont{operators}{bold}{T1}{times}{b}{n}
\SetSymbolFont{NewLetters}{bold}{T1}{times}{b}{it}
\SetMathAlphabet{\mathrm}{bold}{T1}{times}{b}{n}
\SetMathAlphabet{\mathit}{bold}{T1}{times}{b}{it}
\SetMathAlphabet{\mathbf}{bold}{T1}{times}{b}{n}
\SetMathAlphabet{\mathtt}{bold}{OT1}{pcr}{b}{n}
\SetSymbolFont{symbols}{bold}{OMS}{cmsy}{b}{n}
\renewcommand\boldmath{\@nomath\boldmath\mathversion{bold}}}
\makeatother

\usepackage{booktabs}
\usepackage{etoolbox}
\usepackage{float}
\usepackage{tabularx}
\floatstyle{ruled}
\newfloat{algorithm}{tbp}{loa}
\floatname{algorithm}{Algorithm}
\usepackage{xspace}
\usepackage[hidelinks,unicode,hypertexnames=false]{hyperref}

\newcommand{\kv}{\mbox{FILVEN}\xspace}
\newcommand{\kraftcore}{\mbox{KRAFT-Core}\xspace}
\newcommand{\kraftclean}{\mbox{KRAFT-Clean}\xspace}
\newcommand{\orcid}[1]{\href{https://orcid.org/#1}{\includegraphics[height=9pt]{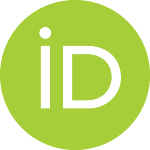}}}

\makeatletter
\newcommand{\submissionfolio}{%
  \def\@oddfoot{\hfill{\footerpagefont\thepage}}%
  \def\@evenfoot{{\footerpagefont\thepage}\hfill}}
\apptocmd{\ps@headings}{\submissionfolio}{}{}
\apptocmd{\ps@titlepage}{\submissionfolio}{}{}
\patchcmd{\@maketitle}{Digital Object Identifier\space\@doi}{}{}{}
\patchcmd{\thebibliography}{\addcontentsline}{\phantomsection\addcontentsline}{}{}
\patchcmd{\iheaderfont}{\fontshape{sl}}{\fontshape{it}}{}{}
\newlength{\filvenabstractwidth}
\let\abstractwidth\filvenabstractwidth
\makeatother

\newcommand{\dB}{\,dB\xspace}

\begin{document}
\pagestyle{headings}
\history{}
\doi{}\vol{}\year{}
\title{FILVEN: Training-Free Sparse Stereo Matching and Layered Novel View Synthesis on a CPU}
\author{JAROSLAV VENJARSKI\,\orcid{0000-0001-7944-4891},
RICHARD FIL\'{A}K,
GREGOR ROZINAJ\,\orcid{0000-0001-7554-4748},\\
MAREK VAN\v{C}O\,\orcid{0000-0003-3929-0183},
AND IVAN MIN\'{A}RIK\,\orcid{0000-0002-7973-0123}}
\hypersetup{pdftitle={FILVEN: Training-Free Sparse Stereo Matching and Layered Novel View Synthesis on a CPU},
pdfkeywords={Feature matching, layered rendering, novel view synthesis, stereo vision, telepresence},
pdfauthor={Jaroslav Venjarski, Richard Filák, Gregor Rozinaj, Marek Vančo, Ivan Minárik}}
\address{Slovak University of Technology in Bratislava, Faculty of Electrical Engineering and Information Technology, Institute of Multimedia Information and Communication Technologies, 812 19 Bratislava, Slovakia}
\tfootnote{This work was supported in part by the Faculty of Electrical Engineering and Information Technology of the Slovak University of Technology in Bratislava under Contract FEI-VZ-PIT-2025-05. Additional support came from \textit{ESG AI Agent within an Orchestrated Multi-Agent AI Architecture for ESG Reporting} (Project 401101D024, Call PSK-MH-011-2024-DV-EFRR) and \textit{Research, Development, Testing and Validation of the Integration of AI-Driven 5G/6G with Edge Computing for Ultra-Low-Latency, Reliable and Secure Communication Systems with Potential Applications in Industry, Transport and Healthcare} (Project NFP401101C689, Call PSK-MSVVM-020-2024-DV-EFRR). The KEGA project \textit{Modern Educational Tools for Nanotechnology in Agriculture: A University Textbook and a Digital Platform} also supported this work (Project 031SPU-4/2026).}
\markboth{Venjarski \headeretal: FILVEN for Layered Novel View Synthesis}
{Venjarski \headeretal: FILVEN for Layered Novel View Synthesis}
\corresp{Corresponding author: Jaroslav Venjarski (e-mail: jaroslav.venjarski@stuba.sk).}

\begin{abstract}
Synthesising a novel view midway between two cameras requires accurate image correspondences and a representation of scene geometry. Even accurate matches can produce visible distortions when a single mesh connects a foreground subject to a distant background. We present FILVEN, a training-free method for sparse stereo matching and layered novel view synthesis from rectified image pairs. FILVEN searches for corresponding patches along scanlines, verifies matches through neighbourhood consistency, and uses their disparity distribution to choose between a single mesh and separate foreground and background meshes. The layered representation estimates visibility directly from the input images without requiring a depth sensor. Across 12 rendered scenes sharing six camera placements at a 12\,cm baseline, two-layer synthesis improved the mean peak signal-to-noise ratio by 3.24\,dB over a single mesh using identical matches. With the same synthesis procedure for all matchers, FILVEN outperformed our earlier training-free stereo matcher (KRAFT-Clean) by 2.57\,dB and scored 0.02\,dB below a learned feature matcher (LoFTR). Across seven recorded multiview sequences, FILVEN achieved 26.70\,dB, compared with 21.20\,dB for KRAFT-Clean and 27.36\,dB for LoFTR. The automatic layer selection rule occasionally missed opportunities to improve reconstruction quality in more complex scenes. On a desktop processor, matching took a median of 72\,ms per image pair at $626 \times 555$ pixels. Two-layer synthesis required 4.62\,s at full high-definition resolution, limiting real-time deployment of the current Python implementation.
\end{abstract}


\titlepgskip=-21pt
\maketitle

\section{Introduction}
\label{sec:introduction}
\PARstart{T}{wo} cameras on opposite sides of a display can provide a virtual view from its centre. Given a rectified stereo pair, a system can match points, triangulate them, warp both images halfway and blend them \cite{chen1993view,seitz1996view}. The quality of the resulting view depends on the correspondences and on how the surface between them is modelled.

Keypoint Robust and Adaptive Feature Tracking (KRAFT) \cite{venjarski_kraft} is a training-free matcher designed for this setting. It describes gradient-based keypoints by raw patches and filters the matches with a depth-consistency check based on semi-global matching \cite{hirschmuller2008stereo} and with a quadrant-based normalised cross-correlation (NCC). Its evaluation measured precision as the share of matches consistent with a fundamental matrix estimated by random sample consensus (RANSAC) \cite{fischler1981ransac} from the same matches. Two questions were left open: how precise the matches are with respect to ground-truth disparity, and how good the synthesised novel view is with respect to a real camera at the same place. Throughout the paper, the novel view is the view halfway between the two cameras.

To separate the effect of matching from that of the scene model, we make the following contributions.
\begin{itemize}
\item \textbf{A ground-truth evaluation of sparse matchers for novel view synthesis.} We measure matches against ground-truth disparity and the synthesised view against the true middle camera, on Middlebury \cite{scharstein2014high,scharstein2007learning,hirschmuller2007evaluation}, the Stanford Light Field archive \cite{stanford_lf}, and rendered scenes with people.
\item \textbf{\kv, a new training-free cascade.} \kv (Foreground-aware Interpolation with a Layered View ENgine) builds on KRAFT. It replaces the dense-stereo depth check by a scanline search with mutual-best selection, neighbour support and sub-pixel re-localisation, and estimates its disparity search range from the image pair. It runs on a central processing unit (CPU).
\item \textbf{A two-layer synthesis from sparse matches.} For scenes with a foreground subject, matches are split into two disparity layers, each with its own mesh, a foreground mask is estimated without any depth input, and the novel view is composed with respect to visibility. Holding the matches fixed lets us measure how much the scene model contributes to image quality.
\item \textbf{A staged evaluation on rendered and recorded scenes.} We distinguish tests with decision rules specified in advance from exploratory comparisons. An early test failed on repetitive backgrounds. The revised method was subsequently tested in two new rooms and on seven recorded sequences.
\end{itemize}

The comparisons also expose a limit of match precision as a proxy for view quality. On rendered set 3, \kv produced a higher fraction of accurate matches on the person than the Local Feature Transformer (LoFTR) \cite{sun2021loftr}, yet their mean peak signal-to-noise ratio (PSNR) differed by only 0.02\dB at 12\,cm. On recorded sequences, LoFTR had the higher mean PSNR. Section~\ref{sec:final} reports the uncertainty of the rendered-scene comparison.

\section{Related Work}
\label{sec:related}
\subsection{Sparse and Semi-Dense Matching}
The scale-invariant feature transform (SIFT) \cite{lowe2004distinctive} and its successors detect keypoints, describe them, and match descriptors, usually with a ratio test. They are built for invariance to scale and rotation, which a rectified stereo pair does not need. Learned pipelines replace the hand-crafted parts: SuperPoint \cite{detone2018superpoint} learns the detector and descriptor, SuperGlue \cite{sarlin2020superglue} and LightGlue \cite{lindenberger2023lightglue} learn the matching, and LoFTR \cite{sun2021loftr} drops the detector and matches semi-densely with a transformer. These learned pipelines rely on pretrained weights. We report LoFTR inference times on a CPU and a graphics processing unit (GPU) in Section~\ref{sec:runtime}. KRAFT \cite{venjarski_kraft} uses classical operations throughout.

\subsection{View Synthesis for Telepresence}
The motivation of this work is the loss of eye contact in a video call, in which the camera is not where the remote person looks. Early systems corrected the gaze or synthesised a virtual camera from a stereo pair by dense stereo \cite{scharstein1996view,criminisi2003gaze,yang2004eye}; later home systems added depth cameras \cite{kuster2012gaze}. Our earlier work synthesised a new view by warping driven by detected landmarks \cite{venjarski_filak_nvs}; related work of the same group studied depth map interpolation \cite{venjarski_depthinterp}, layered depth images for virtual views \cite{venjarski_ldi}, and foreground segmentation from keypoints \cite{venjarski_segm}. The present work replaces landmarks, which exist only where a landmark model has been trained, by general sparse matches over the whole image, and a single warp by two layers. Systems with many cameras reach high quality: virtualised reality \cite{kanade1997virtualized}, the two-layer video of Zitnick \emph{et al.} \cite{zitnick2004high}, and recent telepresence systems \cite{lawrence2021starline,tu2024telealoha}. Free-viewpoint television \cite{tanimoto2011ftv} studied rows of parallel cameras, and its public sequences \cite{nagoya_data} are the real data of our final evaluation. Most of these systems use dense depth or many cameras; we ask how far sparse matches from two cameras go.

\subsection{Image-Based Rendering and Learned View Synthesis}
Light field rendering \cite{levoy1996light}, the Lumigraph \cite{gortler1996lumigraph} and its unstructured version \cite{buehler2001unstructured} interpolate many densely sampled views with little or approximate geometry. Learned methods predict the target view from few inputs: DeepStereo \cite{flynn2016deepstereo}, learned light field cameras \cite{kalantari2016learning}, soft 3-D reconstruction \cite{penner2017soft}, local light field fusion \cite{mildenhall2019llff}, and multiplane images from two or one views \cite{zhou2018stereo,tucker2020single}. Single-image methods inpaint the disoccluded background in a layered representation \cite{shih20203d,wiles2020synsin}. Immersive video used layered meshes \cite{broxton2020immersive}. Generalisable radiance fields \cite{yu2021pixelnerf,wang2021ibrnet} and feed-forward Gaussian splatting \cite{charatan2024pixelsplat,chen2024mvsplat,zheng2024gps} extend this to wide baselines. The learned approaches use trained scene or image priors. In video frame interpolation, flow-based warping \cite{jiang2018superslomo,niklaus2020softmax} faces the same problem as novel view synthesis from two cameras, occlusion and large displacement.

\subsection{Matching and Outlier Rejection}
Neighbourhood consensus is a classical idea: grid-based motion statistics \cite{bian2017gms}, locality preserving matching \cite{ma2019lpm} and AdaLAM \cite{cavalli2020adalam} reject matches that disagree with their neighbourhood. The support test of \kv is of this kind, reduced to the one-dimensional disparity of a rectified pair. Local similarity measures for stereo include NCC, the census transform \cite{zabih1994census} and slanted-window PatchMatch \cite{bleyer2011patchmatch}. Recent learned matchers are more robust and partly faster \cite{wang2024eloftr,edstedt2024roma,wang2024dust3r}, and learned stereo produces dense disparity with high accuracy \cite{lipson2021raftstereo,xu2023igev,wen2025foundationstereo}. We did not evaluate the latest dense models; this is a limit of the comparison (Section~\ref{sec:limitations}).

\subsection{Confidence and Choosing a Strategy}
Confidence measures predict where a disparity is wrong \cite{hu2012confidence,park2015leveraging,poggi2022confidence}. They address dense stereo and single pixels, whereas we ask which of several complete synthesis strategies fits a whole scene. Our indicators (coverage, layering, ambiguity, left--right consistency, photometric self-check) are of the same kind, aggregated over the image. We use prespecified decision rules for designated tests of these scene-level choices, following the distinction between confirmatory and exploratory analysis \cite{nosek2018prereg}.

\subsection{Dense Stereo and Optical Flow}
Dense stereo assigns a disparity to every pixel \cite{scharstein2002taxonomy}. Semi-global matching \cite{hirschmuller2008stereo} remains the standard classical method. Recurrent All-Pairs Field Transforms (RAFT) \cite{teed2020raft} can serve the same purpose on a rectified pair. A dense disparity map can be warped to the novel view directly; its weak points are occlusions and textureless areas, where the disparity is unreliable.

\subsection{View Interpolation and Layered Representations}
View interpolation from correspondences goes back to Chen and Williams \cite{chen1993view} and to view morphing \cite{seitz1996view}. A single mesh over the whole image cannot represent a depth discontinuity, which motivated layered models: layers of coherent motion \cite{wang1994representing}, layered depth images \cite{shade1998layered}, the two-layer representation with matting of Zitnick \emph{et al.} \cite{zitnick2004high}, and learned multiplane images \cite{zhou2018stereo}. Neural radiance fields \cite{mildenhall2020nerf} and 3-D Gaussian splatting \cite{kerbl20233d} reach high quality but are optimised per scene from many posed views, which is a different setting from a single stereo pair. We also evaluate two video interpolation methods trained on temporal motion. Real-Time Intermediate Flow Estimation (RIFE) \cite{huang2022rife} and Frame Interpolation for Large Motion (FILM) \cite{reda2022film} predict an intermediate image from two inputs. Our layered synthesis differs from \cite{zitnick2004high} in its input: it starts from a few thousand sparse matches rather than from dense per-segment disparity, and it derives the layer assignment and the foreground mask from those matches.

\section{The Original KRAFT Under Ground Truth}
\label{sec:original}
We re-implemented the original pipeline from its released source and evaluated it on the 15 half-resolution training pairs of the Middlebury 2014 benchmark \cite{scharstein2014high}. A match is counted as correct if its right point lies within 3\,px of the position given by the ground-truth disparity, and only non-occluded left points are evaluated. Table~\ref{tab:gt} shows the result. The RANSAC-inlier metric reports 84.6\% for \kraftclean, whereas the ground-truth precision is 70.9\%; the fitted-model inlier ratio can overstate correspondence precision because a false match can still lie on the estimated epipolar line. Semi-global block matching (SGBM) sampled at the same keypoints is more precise and yields many more correct matches, and the depth filter of \kraftclean lowers the precision instead of raising it on these data. Middlebury 2014 has a wider baseline than the scenes KRAFT was designed for, so these numbers describe a hard case; they nevertheless show that the inlier ratio alone does not characterise the matches, and they motivate both the ground-truth protocol and the redesign of the cascade.

\begin{table}[t]
\caption{Model inliers and ground-truth match precision on 15 half-resolution Middlebury 2014 training pairs. The 3\,px tolerance applies to the ground-truth rows only.}
\label{tab:gt}
\centering
\begin{tabular}{lc}
\toprule
Method and criterion & Fraction \\
\midrule
\kraftclean, RANSAC-inlier metric of \cite{venjarski_kraft} & 84.6\% \\
\kraftclean, ground truth & 70.9\% \\
SGBM at the same keypoints, ground truth & 90.3\% \\
SIFT with ratio test, ground truth & 91.2\% \\
\bottomrule
\end{tabular}
\end{table}

\section{Method}
\label{sec:method}
\begin{figure*}[t]
\centering
\includegraphics[width=0.93\textwidth]{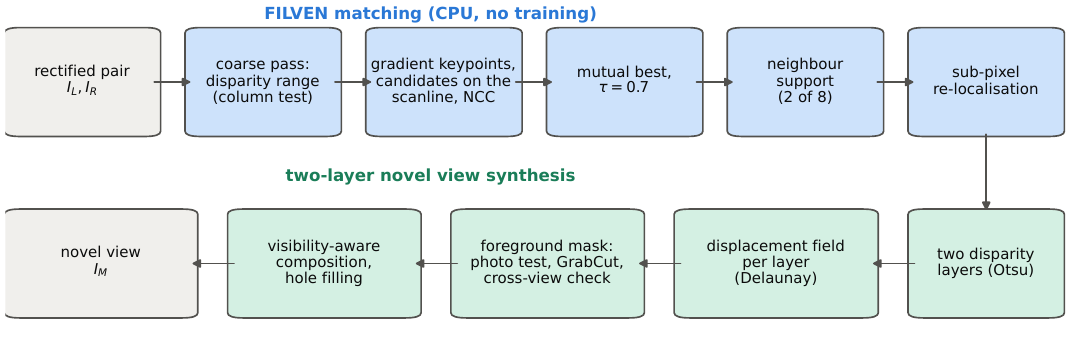}
\caption{FILVEN takes a rectified stereo pair and synthesises the midpoint view. The upper row shows sparse matching. The lower row follows the two-layer branch. When the disparities fail the separation or support tests, the method returns a single mesh instead.}
\label{fig:pipeline}
\end{figure*}

\begin{figure*}[t]
\centering
\begingroup
\fontfamily{formata}\fontseries{n}\fontsize{8}{9.5}\selectfont
\setlength{\tabcolsep}{4pt}
\begin{tabular}{@{}ccccc@{}}
Left input & Match disparities & Layer assignment & Foreground mask & \\
\includegraphics[height=46.8bp]{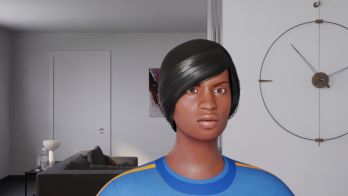} & \includegraphics[height=46.8bp]{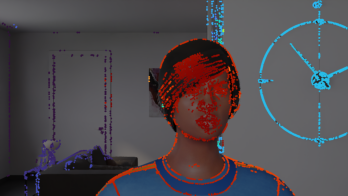} & \includegraphics[height=46.8bp]{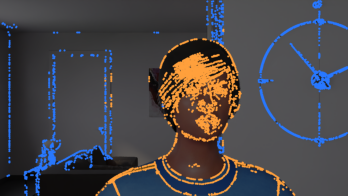} & \includegraphics[height=46.8bp]{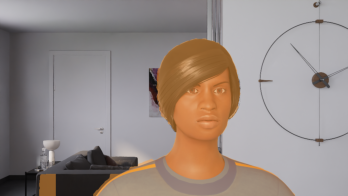} &
\raisebox{19bp}{\shortstack{Set 3, scene p04\\12\,cm baseline}}\\[4pt]
Single mesh & Two layers & Reference view & Single-mesh error & Two-layer error\\
\includegraphics[height=46.8bp]{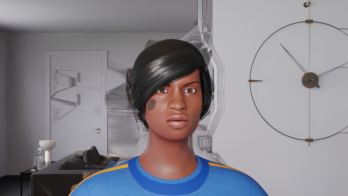} & \includegraphics[height=46.8bp]{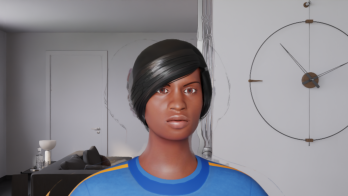} & \includegraphics[height=46.8bp]{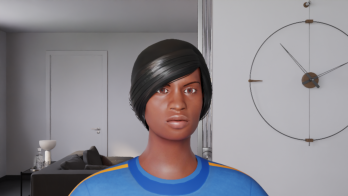} & \includegraphics[height=46.8bp]{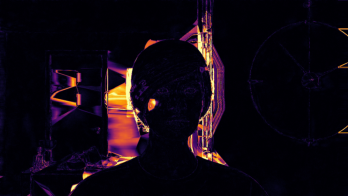} & \includegraphics[height=46.8bp]{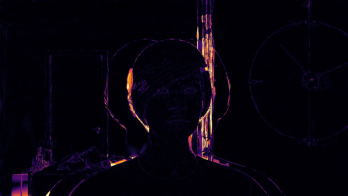}
\end{tabular}
\endgroup
\caption{Intermediate results on scene p04 of set 3: the matches coloured by disparity, their split into two layers (orange near, blue far), the foreground mask without any depth input, the result of a single mesh and of two layers, and the absolute error of both against the true novel view.}
\label{fig:stages}
\end{figure*}

Fig.~\ref{fig:pipeline} gives an overview of the method and Fig.~\ref{fig:stages} shows its intermediate results on one scene.

Matching uses grey-scale versions of the rectified input images, while mask estimation and synthesis use their colour values. For images $I_L,I_R$ of width $W$, a left point $(x,y)$ with disparity $d\geq0$ projects to $(x-d,y)$ in the right image.

\subsection{The \kv Matching Cascade}
\label{sec:cascade}
\textbf{Keypoints.} As in KRAFT \cite{venjarski_kraft}, keypoints are local maxima of the Sobel gradient magnitude in a $3 \times 3$ neighbourhood that exceed the 90th percentile of the non-zero gradient magnitudes of the image. Each keypoint is described by its $9 \times 9$ patch, normalised to zero mean and unit norm.

\textbf{Scanline candidates.} For a left keypoint at $(x, y)$, every right keypoint at $(x - d, y')$ with $0 \le d \le d_{\max}$ and $|y' - y| \le 1$ is a candidate. Its score is the NCC of the two patches, which for normalised patches is their inner product.

\textbf{Mutual best.} A candidate pair is kept if it has the highest score among all candidates of its left keypoint and among all candidates of its right keypoint, and if the score is at least $\tau = 0.7$.

\textbf{Neighbour support.} Let $d_i$ be the disparity of match $i$ and $\mathcal{N}_i$ its (at most) $K = 8$ nearest matches in the left image within a radius of 30\,px. Match $i$ is kept if
\begin{equation}
\bigl|\{ j \in \mathcal{N}_i : |d_j - d_i| \le 2\,\mathrm{px} \}\bigr| \ge 2 .
\label{eq:support}
\end{equation}
This step replaces the dense-stereo depth check of \kraftclean with a local comparison of disparities among neighbouring matches.

\textbf{Sub-pixel re-localisation.} The right point is finally re-located on the row of the left point: the NCC is evaluated densely at integer offsets within $\pm 3$\,px of the matched position and a parabola through the maximum and its two neighbours gives the sub-pixel position. Without this step the right point is tied to a detected keypoint, which may lie on a neighbouring row and is quantised to whole pixels.

Algorithm~\ref{alg:kv} summarises the cascade.

\begin{algorithm}[t]
\caption{\kv matching}
\label{alg:kv}
\small
\begin{tabularx}{\columnwidth}{@{}r@{\quad}X@{}}
& \textbf{Input} Rectified grey-scale images $I_L,I_R$.\\
1 & Estimate $d_{\max}$ from the coarse matches (Section~\ref{sec:range}).\\
2 & Detect gradient maxima above the 90th percentile in each image and normalise their $9\times9$ patches.\\
3 & For each left keypoint $i$, collect right candidates $j$ with $0\le x_i-x_j\le d_{\max}$ and $|y_i-y_j|\le1$.\\
4 & Score each candidate by the inner product of the two normalised patches.\\
5 & Retain mutually best pairs with score at least $\tau$.\\
6 & Discard pairs without the neighbour support in \eqref{eq:support}.\\
7 & For each retained pair, evaluate NCC at offsets $-3,\ldots,3$ on row $y_i$ and refine $x_j$ by a parabolic fit.\\
& \textbf{Output} The refined match set.\\
\end{tabularx}
\end{algorithm}

The parameters $(\tau, K, \text{radius}, \text{tolerance}, \text{support})$ were selected on eight Middlebury 2014 pairs and have not been changed since. A ratio test and the quadrant NCC of the original method were evaluated as optional steps and brought no measurable gain, so they are not part of the cascade.

\subsection{Automatic Disparity Range}
\label{sec:range}
The search range $d_{\max}$ determines both the cost and the risk of false matches. Instead of a fixed fraction of the image width, we estimate it from the pair. The cascade is first run on images reduced four times, with the whole width as its range. Coarse matches are grouped by disparity, a new group starting at every gap larger than 2\% of the width. We discard a group whose left points span at most 2\,px horizontally between the 5th and 95th percentiles. This filters clusters that can arise when one vertical edge is matched to another. The range is then
\begin{equation}
d_{\max} = 1.2 \cdot 4 \cdot P_{99.5}(d^{\mathrm{coarse}}) + 16\,\mathrm{px},
\end{equation}
where $P_{99.5}$ is the 99.5th percentile of the remaining coarse disparities. The need for the column test was found on the failed confirmation run described in Section~\ref{sec:failure}.

\subsection{Single-Mesh Synthesis}
\label{sec:single}
A match with left point $\mathbf{p}_L$ and right point $\mathbf{p}_R$ defines a vertex $\mathbf{m} = (\mathbf{p}_L + \mathbf{p}_R)/2$ in the novel view with displacement $\mathbf{u} = \mathbf{p}_L - \mathbf{p}_R$. The vertices are triangulated (Delaunay) and the displacement is interpolated linearly inside each triangle, which is equivalent to a piecewise affine warp. Auxiliary vertices on the image border take the displacement of the nearest match. The novel view is
\begin{equation}
I_M(\mathbf{x}) = \tfrac{1}{2}\, I_L\bigl(\mathbf{x} + \tfrac{1}{2}\mathbf{u}(\mathbf{x})\bigr) + \tfrac{1}{2}\, I_R\bigl(\mathbf{x} - \tfrac{1}{2}\mathbf{u}(\mathbf{x})\bigr).
\label{eq:blend}
\end{equation}
Equation~\eqref{eq:blend} defines the single-mesh synthesis used for the matched comparisons in Table~\ref{tab:midd} and as the single-mesh control elsewhere.

\subsection{Two-Layer Synthesis}
\label{sec:layered}
A single mesh interpolates the displacement across a depth discontinuity, so pixels next to a foreground subject receive a displacement that belongs neither to the subject nor to the background. The two-layer synthesis proceeds as follows.

\textbf{Layer split.} The horizontal disparities of the matches are thresholded by Otsu's method \cite{otsu1979threshold} on the interval between their 1st and 99th percentile. Two layers are used if both contain at least 10 matches and their median disparities differ by at least 5\% of the image width; otherwise the single-mesh synthesis is used. Matches whose neighbours mostly belong to the other layer, and matches that deviate from the local median displacement of their own layer by more than $\max(4\,\mathrm{px}, 3\,\mathrm{MAD})$, are removed. Here MAD denotes the median absolute deviation. If fewer than 10 matches of either layer remain, a single mesh of the remaining matches is used.

\textbf{Displacement fields.} For each layer, a dense displacement field is built in the coordinates of the left, right and novel view: linear inside the triangulation of the layer's matches and equal to the nearest match outside it.

\textbf{Foreground mask.} In each input image, a pixel is assigned to the foreground if the foreground displacement predicts the other image better than the background displacement, measured by the mean absolute colour difference in a $9 \times 9$ window with a margin of two grey levels; where neither layer is clearly better, the pixel takes the layer of the nearest match. Pixels where a match and the photometric test agree seed a GrabCut colour model \cite{rother2004grabcut}, which refines the mask. Connected foreground components that contain fewer than 20 foreground matches are removed. Finally, the two masks are checked against each other: because the foreground is the front layer, a foreground pixel of one view, moved by the foreground displacement, must land on the foreground of the other view (dilated by 15\,px) or outside the image. This removes mask regions that leak into a textureless background.

\textbf{Composition.} The foreground colour is taken from both inputs through their masks. The background colour is taken only from the inputs in which the background is not hidden by the foreground; background that is hidden in both inputs but visible in the novel view is inpainted. The two are composed with a feathered alpha.

No depth map, segmentation network or user input is involved; the layers, the masks and the visibility all follow from the sparse matches and the two images.

\subsection{Choosing the Scene Model}
\label{sec:select}
Layers help when there is a subject in front of a background and can hurt on smooth depth. We compared three rules that decide without any reference view. Let $e_1$ and $e_2$ be the mean absolute errors with which the single-mesh and the two-layer model predict one input image from the other, and $e_D$ the error of the dense SGBM disparity.
\begin{itemize}
\item \textbf{R1, photometric self-check:} two layers if the matches split and $e_2 < 0.97\, e_1$.
\item \textbf{R2, disparity separation:} use two layers when both have sufficient support and their median disparities differ by at least 5\% of the image width (Section~\ref{sec:layered}). R2 is the primary FILVEN rule. The later variant R4 removes the separation threshold and retains the support checks.
\item \textbf{R3, three-way:} dense warping if $e_D / e_1 \le 1.45$ and $e_2 / e_1 \ge 0.94$, otherwise R2.
\end{itemize}
In addition, a decision tree was trained on 22 indicators computed from the matches, the dense disparity, the self-check and the mask: density and coverage of the matches, the largest hole, the relative disparity range, span and spread of disparities, separability of two disparity modes (the Otsu between-class ratio), the distance between the layers, the share of keypoints with a second, nearly as good candidate elsewhere on the scanline, left--right consistency of SGBM, its agreement with the matches, and the area, agreement and compactness of the masks.

\section{Experimental Protocol}
\label{sec:protocol}
\subsection{Development and Confirmation Sets}
For the designated confirmation tests, we recorded the datasets, metrics and numerical decision rules in a dated research log and identified the corresponding code version. Table~\ref{tab:data} gives the role of each dataset. When a failed test informed a correction, we treated subsequent runs on those data as development. Comparisons added after a test and analyses of previously used data are identified separately.

\begin{table}[t]
\caption{Datasets and their role. ``Confirmation'' means that the method was frozen before the data were seen.}
\label{tab:data}
\centering
\begin{tabularx}{\columnwidth}{@{}>{\raggedright\arraybackslash}p{2.55cm}c>{\raggedright\arraybackslash}X@{}}
\toprule
Dataset & Units & Role \\
\midrule
Middlebury 2014 \cite{scharstein2014high}, half res. & 8 + 7 & cascade development / confirmation of match precision \\
Middlebury 2006 \cite{hirschmuller2007evaluation}, views 1, 5 $\rightarrow$ 3 & 7 + 14 & synthesis development / confirmation \\
Middlebury 2005 \cite{scharstein2007learning} & 9 & confirmation of the layer criterion \\
Stanford Light Field \cite{stanford_lf} & 13 $\times$ 2 & confirmation, narrow and wide baseline \\
PEOPLE (from \cite{venjarski_kraft}) & 7 + 10 & layered-synthesis development / held-out \\
Rendered people, set 1 & 12 $\times$ 4 & confirmation with exact depth \\
Rendered people, set 2 & 12 $\times$ 4 & confirmation (failed), then development \\
Rendered people, set 3 (two new rooms) & 12 $\times$ 4 & final confirmation at 12\,cm, other baselines descriptive \\
Rendered set 4 (mixed scenes) & 24 & test of the selector \\
Real sequences \cite{nagoya_data} & 7 $\times$ 3 & final confirmation on real images \\
Rendered set 5 (two further rooms) & 24 & confirmation of rule R4 \\
Middlebury 2001, 2003 \cite{scharstein2002taxonomy,scharstein2003high} & 7 & smooth scenes, rule R4 \\
\bottomrule
\end{tabularx}
\end{table}

\subsection{Rendered Scenes With People}
The PEOPLE images of \cite{venjarski_kraft} come without depth or camera parameters. To measure match precision on a person we rendered our own scenes in Blender: 12 parametric human models per set created with MakeHuman Plugin for Blender (MPFB), placed about 1\,m from a 50\,mm camera in a furnished room, with a middle camera and left/right cameras at baselines of 6, 12, 24 and 48\,cm, and an exact depth map for every view. Set 2 uses 12 different people at another place in the same room; three of them wear clothing with vertical stripes, a repetitive pattern along the scanline. Set 3 moves to two other scenes with free licences, a furnished flat \cite{scene_flat} and a monastery courtyard \cite{scene_monk}, with three places each (two people per place) and new combinations of body, skin, hair and clothing; the places were chosen by a deterministic search for free floor and a rich background. The monastery contains repeated columns and arches. The stripes of the garments of four people (p00, p07, p08, p11) come from the asset textures; they were noticed after rendering and recorded before any method was run. The fill light at the camera follows the exposure of the scene ($12\,\mathrm{W} \cdot 2^{-\mathrm{EV}}$, where EV is the exposure value).

\subsection{Baselines}
Sparse and semi-dense matchers: the original \kraftcore and \kraftclean, SIFT with a ratio test of 0.8, SuperPoint with LightGlue (SP+LG), and LoFTR. The sparse matchers share a synthesis procedure in the controlled comparisons. Table~\ref{tab:set1} reproduces an earlier pipeline comparison with different synthesis procedures, followed by a matched post hoc analysis. Dense methods: SGBM and RAFT, each with a visibility-aware dense synthesis that uses both disparity maps. On the final confirmation set, the learned frame interpolators RIFE 4.25 \cite{huang2022rife} and FILM \cite{reda2022film} were run with their published weights at $t = 0.5$.

\subsection{Metrics and Statistics}
The main metric is the PSNR of the synthesised view relative to the reference view, computed in an inner crop (without 10\% of the width on each side and 5\% of the height at the top and bottom), which limits border effects while retaining occlusions within the crop. The structural similarity index (SSIM) \cite{wang2004image} is reported as a secondary metric. On rendered scenes we also report the PSNR in the dilated region of the person. Match precision is the share of matches within 3\,px of the ground-truth position. Paired differences between methods are tested with the Wilcoxon signed-rank test \cite{wilcoxon1945individual} over scenes. For recorded video we first average the three sampled frames of each sequence, then compare the seven paired sequence means. The reported tests concern individual contrasts, and their interpretation depends on the unit of analysis.

\section{Results}
\label{sec:results}
\subsection{Novel View Synthesis on Middlebury 2006}
Table~\ref{tab:midd} shows the 14 confirmation scenes. \kv exceeds \kraftclean by 8.47\dB (better in 14 of 14 scenes, $p = 0.0001$) and \kraftcore by 4.17\dB. It also exceeds the dense SGBM control by 2.63\dB; against a stronger, visibility-aware dense synthesis added after the run, the margin is 1.57\dB with SGBM disparity and 0.26\dB with ground-truth disparity. LoFTR is 0.44\dB above \kv, which is not significant ($p = 0.079$).

Precision alone does not explain the ranking. SIFT has 93.8\% precision but only about 1200 matches and reaches 27.7\dB. Reading the SGBM disparity or the RAFT flow at the keypoints of \kv gives matches of similar or higher precision, yet a view that is 1.9 to 2.3\dB worse. We hypothesise that the neighbour-support step removes matches at depth edges, which are correct as correspondences but harmful as mesh vertices; this has not been verified.

\begin{table}[t]
\caption{Middlebury 2006, 14 confirmation scenes, views 1 and 5 to view 3. All sparse methods use the single-mesh synthesis.}
\label{tab:midd}
\centering
\begin{tabular}{lcccc}
\toprule
Method & PSNR & SSIM & Matches & Prec. \\
\midrule
LoFTR & 36.61 & -- & 3787 & 96.1\% \\
\textbf{\kv} & \textbf{36.17} & 0.966 & 3161 & 97.1\% \\
SGBM at \kv keypoints & 34.29 & 0.954 & 3559 & 96.1\% \\
SP+LG & 34.24 & 0.948 & 1174 & 90.3\% \\
RAFT at \kv keypoints & 33.85 & -- & 3661 & 99.1\% \\
Dense SGBM & 33.54 & 0.958 & -- & -- \\
Dense RAFT & 32.42 & -- & -- & -- \\
\kraftcore & 32.00 & 0.943 & 2554 & 91.8\% \\
SIFT + ratio test & 27.73 & 0.888 & 1199 & 93.8\% \\
\kraftclean & 27.70 & 0.849 & 293 & 89.1\% \\
Blend without warping & 19.54 & 0.553 & -- & -- \\
\bottomrule
\end{tabular}
\end{table}

\subsection{Stanford Light Field Archive}
The fixed-range version used in this experiment was evaluated on 13 scenes, with the centre row of the $17 \times 17$ grid and two baselines (Table~\ref{tab:stanford}). \kv with the automatic choice between one and two layers exceeds \kraftclean by 5.79\dB on the wide baseline ($p = 0.006$) and by 5.32\dB on the narrow one ($p = 0.0002$), and does not differ significantly from dense SGBM. LoFTR exceeds \kv by 1.36\dB (wide, $p = 0.048$) and 1.47\dB (narrow, $p = 0.022$); both gaps exceed the 0.44\dB difference observed on Middlebury 2006. One scene failed outright because its disparity exceeded the fixed search range used in this run, which led to the automatic range of Section~\ref{sec:range}.

\begin{table}[t]
\caption{Stanford Light Field archive, 13 scenes, PSNR in dB.}
\label{tab:stanford}
\centering
\begin{tabular}{lcc}
\toprule
Method & Wide & Narrow \\
\midrule
LoFTR & 33.41 & 35.77 \\
SP+LG & 32.90 & 34.68 \\
\textbf{\kv, one or two layers} & \textbf{32.05} & \textbf{34.30} \\
\kv, single mesh & 31.68 & 33.83 \\
Dense SGBM & 31.40 & 34.54 \\
Dense RAFT & 31.28 & 33.68 \\
\kraftcore & 27.75 & 30.36 \\
\kraftclean & 26.26 & 28.98 \\
SIFT + ratio test & 23.26 & 24.84 \\
Blend without warping & 18.12 & 19.83 \\
\bottomrule
\end{tabular}
\end{table}

\subsection{Matches on a Person}
With exact depth from the renderer, the precision of matches on the person can be measured directly (Table~\ref{tab:person}). On all three sets \kv is more precise than LoFTR. On sets 1 and 2 it also returns 1.6 to 1.9 times as many correct matches. on set 3 LoFTR returns more (1235 against 1111). \kraftclean returns few matches on the person. 

\begin{table}[t]
\caption{Match accuracy on the person against rendered depth, at the 12\,cm baseline (mean over 12 people per set).}
\label{tab:person}
\centering
\setlength{\tabcolsep}{3.5pt}
\begin{tabular}{lcccccc}
\toprule
 & \multicolumn{2}{c}{Set 1} & \multicolumn{2}{c}{Set 2} & \multicolumn{2}{c}{Set 3} \\
Method & Prec. & Corr. & Prec. & Corr. & Prec. & Corr. \\
\midrule
\kv & 94.0\% & 1908 & 89.7\% & 2357 & 94.1\% & 1111 \\
LoFTR & 85.0\% & 1183 & 86.6\% & 1233 & 88.8\% & 1235 \\
SP+LG & -- & -- & -- & -- & 80.5\% & 378 \\
\kraftcore & -- & -- & -- & -- & 76.2\% & 227 \\
\kraftclean & 85.1\% & 238 & -- & -- & 78.1\% & 157 \\
\bottomrule
\end{tabular}
\end{table}

\subsection{A Person in Front of a Background}
\begin{figure*}[t]
\centering
\includegraphics[width=\textwidth]{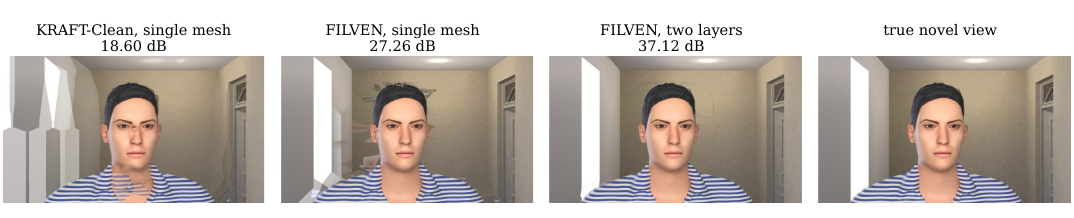}
\caption{Rendered set 1, 12\,cm baseline. From left: original KRAFT-Clean with a single mesh (18.60\dB), \kv matches with a single mesh (27.26\dB), \kv with two layers (37.12\dB), and the true novel view.}
\label{fig:example}
\end{figure*}

On PEOPLE, the single-mesh results for \kv and \kraftclean differed by less than 0.1\dB. For the horizontal pair, both scored only slightly above blending without warping. Changing the mesh while holding the matches fixed produced a much larger gain. With the two-layer synthesis of Section~\ref{sec:layered}, the PSNR on the 10 held-out PEOPLE scenes rose by 4.04\dB for the vertical pair and by 7.27\dB for the horizontal pair, using the same \kv matches. On rendered set 1, layers improved every matcher by 3 to 7\dB. On Middlebury 2006, applying layers whenever the matches split changed PSNR by $-0.13$\dB. On the wide Stanford baseline, automatic selection gained 0.37\dB over a single mesh (Table~\ref{tab:stanford}). Fig.~\ref{fig:example} shows an example.

\subsection{Rendered Sets Across Baselines}
\label{sec:baselines}
Tables~\ref{tab:set1}, \ref{tab:set2} and~\ref{tab:set3b} give the results for all four baselines. We prespecified decision rules for 12\,cm only. Results at the other baselines are descriptive.

\begin{table*}[t]
\caption{Rendered set 1: PSNR of the whole crop / of the person region in dB. The matchers below the first two rows use the single mesh; this was the set-up of the confirmation.}
\label{tab:set1}
\centering
\begin{tabular}{lcccc}
\toprule
Method & 6\,cm & 12\,cm & 24\,cm & 48\,cm \\
\midrule
\textbf{\kv, automatic layers} & \textbf{31.07 / 29.52} & \textbf{27.44 / 26.06} & \textbf{22.42 / 21.72} & \textbf{19.12 / 17.23} \\
\kv, single mesh & 25.40 / 26.01 & 25.01 / 24.24 & 18.39 / 16.13 & 14.51 / 12.15 \\
LoFTR & 27.90 / 26.83 & 23.57 / 22.48 & 17.71 / 17.91 & 14.81 / 12.71 \\
SP+LG & 27.53 / 27.18 & 23.60 / 25.11 & 18.38 / 20.01 & 15.56 / 13.29 \\
Dense SGBM & 26.47 / 25.59 & 22.61 / 24.52 & 18.93 / 19.28 & 15.60 / 14.82 \\
Dense RAFT & 26.16 / 24.02 & 22.07 / 21.12 & 17.95 / 18.13 & 14.26 / 11.17 \\
\kraftcore & 26.24 / 24.91 & 23.54 / 22.53 & 18.35 / 18.06 & 14.75 / 13.15 \\
\kraftclean & 23.24 / 20.06 & 20.33 / 22.57 & 17.09 / 20.42 & 14.32 / 14.17 \\
SIFT + ratio test & 20.44 / 19.41 & 18.28 / 18.01 & 15.27 / 15.11 & 14.06 / 13.42 \\
\bottomrule
\end{tabular}
\end{table*}

On set 1 all four prespecified criteria passed: \kv with automatic layers exceeds \kraftclean by 7.11\dB at 12\,cm in the whole crop. A post-hoc check with the \emph{same} two-layer synthesis for all matchers changes the picture: \kv then showed no statistically significant PSNR difference from LoFTR or SP+LG, and SP+LG is slightly better in the region of the person. With matched synthesis, the mean gains were 4.0\dB over \kraftclean and 3.9\dB over \kraftcore. The layers add 3 to 7\dB to every matcher. Therefore the numbers in Table~\ref{tab:set1} measure the pipeline, and only the post-hoc comparison isolates the matches.

\begin{table*}[t]
\caption{Rendered set 2, confirmation of the \emph{earlier} version: PSNR of the whole crop / of the person region in dB; same synthesis (two layers whenever the matches split) for every matcher. Three criteria failed (Section~\ref{sec:failure}).}
\label{tab:set2}
\centering
\begin{tabular}{lcccc}
\toprule
Method & 6\,cm & 12\,cm & 24\,cm & 48\,cm \\
\midrule
LoFTR & 31.20 / 31.80 & 28.95 / 31.31 & 27.16 / 26.82 & 15.71 / 20.22 \\
SP+LG & 30.26 / 32.29 & 26.65 / 28.82 & 22.99 / 24.87 & 14.15 / 19.82 \\
\kraftcore & 29.29 / 31.53 & 26.85 / 28.67 & 22.94 / 23.59 & 15.07 / 17.96 \\
\kraftclean & 23.25 / 21.61 & 27.05 / 27.84 & 21.94 / 22.83 & 13.58 / 17.13 \\
\kv (earlier version) & 30.99 / 27.69 & 25.26 / 22.76 & 25.69 / 22.51 & 15.86 / 18.32 \\
\kv, single mesh & 27.81 / 25.48 & 23.11 / 22.34 & 19.33 / 19.33 & 15.94 / 17.02 \\
Dense SGBM & 27.37 / 23.89 & 21.94 / 20.04 & 16.96 / 14.19 & 16.67 / 16.50 \\
\bottomrule
\end{tabular}
\end{table*}

\begin{table*}[t]
\caption{Rendered set 3, frozen final version: PSNR of the whole crop / of the person region in dB; same synthesis for every sparse matcher. 12\,cm is the prespecified main baseline.}
\label{tab:set3b}
\centering
\begin{tabular}{lcccc}
\toprule
Method & 6\,cm & 12\,cm & 24\,cm & 48\,cm \\
\midrule
LoFTR & 28.47 / 28.75 & 24.03 / 25.28 & 20.26 / 23.44 & 16.87 / 20.42 \\
SP+LG & 28.00 / 28.39 & 24.13 / 25.95 & 20.08 / 23.49 & 16.62 / 19.65 \\
\textbf{\kv} & \textbf{27.28 / 27.51} & \textbf{24.01 / 24.98} & \textbf{19.64 / 22.46} & \textbf{16.53 / 18.59} \\
\kraftcore & 26.09 / 26.92 & 23.28 / 24.41 & 19.42 / 21.97 & 16.11 / 18.59 \\
\kraftclean & 19.74 / 18.16 & 21.44 / 24.62 & 18.68 / 21.64 & 15.52 / 18.17 \\
Dense SGBM & 24.93 / 23.81 & 21.38 / 22.13 & 18.07 / 18.81 & 14.84 / 16.25 \\
RIFE 4.25 & 26.58 / 25.50 & 21.54 / 19.61 & 14.49 / 11.11 & 12.57 / 10.37 \\
FILM & 22.32 / 18.44 & 15.80 / 12.20 & 13.19 / 10.51 & 11.57 / 10.17 \\
\bottomrule
\end{tabular}
\end{table*}

On set 3, the mean PSNR gap to LoFTR was smallest at 12\,cm (0.02\dB). At 6, 24 and 48\,cm \kv was below LoFTR by 1.19, 0.62 and 0.34\dB, and below SP+LG by 0.72, 0.44 and 0.09\dB. The precision of its matches on the person is the highest at every baseline (97.9, 94.1, 88.0 and 78.3\% against 94.0, 88.8, 80.9 and 65.9\% for LoFTR), so precision does not predict the synthesis quality. Layers add 2.5 to 3.2\dB over the single mesh at every baseline. Learned interpolation loses quickly as the disparity grows: RIFE is 0.70\dB below \kv at 6\,cm, but 5.2\dB below at 24\,cm.

\subsection{Ablation of the Corrections}
\label{sec:ablation}
Table~\ref{tab:ablation} separates the two corrections made after set 2 on the data used for their development. The automatic range with the column test accounts for most of the gain on set 2, and the cross-view check of the masks for the rest. On data without the failure the corrections are neutral: the mean changes between $-0.15$ and $+0.3$\dB except on set 1, where they gain up to 2.0\dB. \emph{All numbers are development numbers.}

\begin{table}[t]
\caption{Ablation of the corrections (development data): mean PSNR in dB. A: two layers without corrections, B: robust disparity range, C: range and mask check (final).}
\label{tab:ablation}
\centering
\begin{tabular}{lccc}
\toprule
Data & A & B & C \\
\midrule
Rendered set 1, 6\,cm & 34.12 & 35.69 & 36.14 \\
Rendered set 1, 12\,cm & 32.36 & 32.86 & 33.02 \\
Rendered set 1, 24\,cm & 24.01 & 24.10 & 25.37 \\
Rendered set 1, 48\,cm & 19.96 & 20.17 & 19.81 \\
Rendered set 2, 6\,cm & 30.99 & 36.93 & 37.06 \\
Rendered set 2, 12\,cm & 25.26 & 31.85 & 33.97 \\
Rendered set 2, 24\,cm & 25.69 & 27.89 & 27.82 \\
Rendered set 2, 48\,cm & 15.86 & 15.88 & 16.03 \\
Middlebury 2005 & 28.36 & 28.36 & 28.24 \\
Middlebury 2006 & 34.73 & 34.73 & 35.01 \\
PEOPLE, horizontal & 24.65 & 24.65 & 24.60 \\
PEOPLE, vertical & 29.42 & 29.42 & 29.63 \\
Stanford, narrow & 35.33 & 35.33 & 35.33 \\
Stanford, wide & 33.31 & 33.31 & 33.35 \\
\bottomrule
\end{tabular}
\end{table}

\subsection{Selecting the Scene Model}
\label{sec:selres}
The rules of Section~\ref{sec:select} were developed on 186 pairs from all datasets that had already been used (Middlebury 2005 and 2006, Stanford, PEOPLE, rendered sets 1 and 2). Table~\ref{tab:select} compares them with fixed strategies, a manual choice (the best strategy for each of the 14 datasets, an upper bound for a manual choice because it knows the true novel view), and the oracle that picks the best strategy per pair. Rule R2 is 0.08\dB below the manual choice and 3.76\dB above the best fixed strategy; the photometric self-check is clearly weaker, and a decision tree, evaluated by leaving out one data group at a time, gains nothing over the single threshold. R3 gains 0.19\dB on average, which is not significant ($p = 0.63$), and was not confirmed on set 3.

\begin{table}[t]
\caption{Selection of the scene model on 186 pairs (development data). S1 single mesh, S2 dense warping, R1--R3 as in Section~\ref{sec:select}; ``loss'' is against the oracle.}
\label{tab:select}
\centering
\setlength{\tabcolsep}{4pt}
\begin{tabular}{lccc}
\toprule
Selection & PSNR & Mean loss & Within 0.1\dB \\
\midrule
Fixed S1 & 26.10 & 4.25 & 21.0\% \\
Fixed S2 & 25.42 & 4.93 & 17.7\% \\
R1, photometric self-check & 28.55 & 1.80 & 59.1\% \\
Lowest prediction error & 28.62 & 1.72 & 60.8\% \\
Decision tree, depth 1--3 & 29.68--29.72 & 0.63--0.67 & 74--76\% \\
\textbf{R2, layering of matches} & \textbf{29.86} & \textbf{0.49} & \textbf{80.1\%} \\
Manual, best per dataset & 29.94 & 0.41 & 80.1\% \\
R3, three-way & 30.05 & 0.30 & 78.0\% \\
Oracle & 30.35 & 0 & 100\% \\
\bottomrule
\end{tabular}
\end{table}

\subsection{A Failed Confirmation and Its Diagnosis}
\label{sec:failure}
Before set 2 was rendered we fixed the pipeline (\kv matches with the automatic range, and two layers whenever the matches split) and four criteria. Three of them failed. At 12\,cm, the pipeline reached 25.26\dB against 28.95\dB for LoFTR and 27.05\dB for \kraftclean with the same synthesis, and three scenes dropped to 14--15\dB, although the precision of the \kv matches on the person was higher than that of LoFTR.

The cause was a chain of three steps. The first version of the automatic range (without the column test) matched vertical edges of the background to each other in the coarse pass and returned 1617--1919\,px instead of about 420\,px. Within that range, a coherent cluster of false matches appeared at a disparity of about 1340\,px, all in one image column, where neighbours make the same error and therefore support each other. The layer split then took this cluster for the foreground, and the person and the background ended up in one layer. With the range fixed by hand to 420\,px, the same pipeline reached 31.92\dB.

\begin{figure}[t]
\centering
\includegraphics[width=\linewidth]{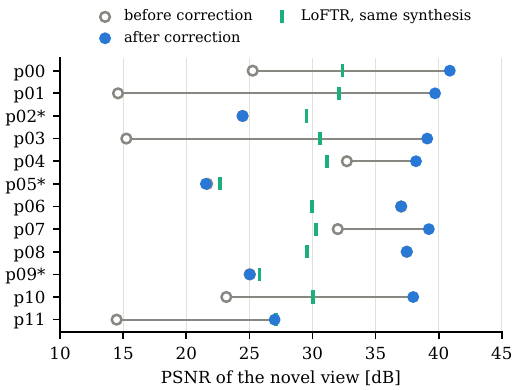}
\caption{Rendered set 2, 12\,cm baseline: PSNR per scene before and after the correction of the range estimate and of the masks, and LoFTR with the same synthesis. Scenes marked with an asterisk contain vertical stripes. Development data.}
\label{fig:set2}
\end{figure}

We corrected the range estimate by the column test and added the cross-view check of the masks. A first attempt that also removed single-column matches from the final match set made the results worse by about 4\dB, because it discarded correct matches on vertical background edges, and was rejected. Fig.~\ref{fig:set2} shows the per-scene result before and after the correction. On set 2 at 12\,cm the corrected pipeline reaches 33.97\dB, against 29.26\dB for LoFTR and 27.32\dB for \kraftclean with the same synthesis; on the other datasets the correction changes the mean PSNR by between $-0.15$ and $+2.0$\dB. \emph{These are development numbers}: the correction was designed on the failures of this very set, so they measure the effect of the correction on the data used to design it. In the region of the person, LoFTR remains better on set 2 (31.69 against 29.90\dB) because of the three people with vertical stripes.

\subsection{Final Confirmation}
\label{sec:final}
\begin{figure}[t]
\centering
\includegraphics[width=\linewidth]{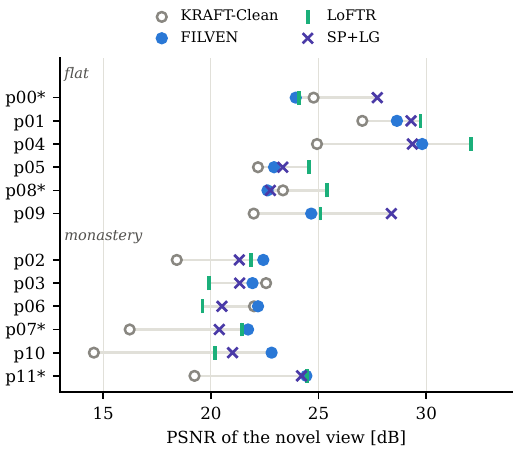}
\caption{Set 3, 12\,cm: PSNR per scene with the same two-layer synthesis for every matcher. An asterisk marks garments with vertical stripes.}
\label{fig:set3}
\end{figure}

The corrected pipeline was frozen (identified by file hashes) and run once on set 3 at the 12\,cm baseline. The criteria had been written before any scene of the set existed; every sparse matcher uses the same two-layer synthesis. Table~\ref{tab:rules} gives the criteria and outcomes, Table~\ref{tab:set3} the results of all arms, and Fig.~\ref{fig:set3} the results per scene.

\begin{table}[t]
\caption{Prespecified criteria of the final confirmation and their outcome (set 3, 12\,cm, 12 scenes).}
\label{tab:rules}
\centering
\renewcommand{\arraystretch}{1.06}
\begin{tabularx}{\columnwidth}{@{}l>{\raggedright\arraybackslash}X>{\raggedright\arraybackslash}p{2.65cm}@{}}
\toprule
 & Criterion & Outcome \\
\midrule
E1 & \kv exceeds \kraftclean by at least 0.5\dB, $p < 0.05$ & passed: $+2.57$\dB, $p = 0.021$ \\
E2 & mean difference to LoFTR and to SP+LG at least $-0.5$\dB & passed: $-0.02$, $-0.12$\dB \\
E3 & two layers exceed a single mesh by at least 0.5\dB, $p < 0.05$ & passed: $+3.24$\dB, $p = 0.0005$ \\
E4 & precision on the person at least that of LoFTR & passed: 94.1\% vs.\ 88.8\% \\
E5 & no scene more than 10\dB below the single mesh & passed: worst $+1.27$\dB \\
\bottomrule
\end{tabularx}
\end{table}

\begin{table}[t]
\caption{Final confirmation, set 3, 12\,cm, mean over 12 scenes. Sparse methods use the two-layer synthesis unless noted. ``Person'' is the PSNR in the dilated region of the person.}
\label{tab:set3}
\centering
\begin{tabular}{lcccc}
\toprule
Method & PSNR & Person & SSIM & Matches \\
\midrule
SP+LG & 24.13 & 25.95 & 0.879 & 2055 \\
LoFTR & 24.03 & 25.28 & 0.895 & 4532 \\
\textbf{\kv} & \textbf{24.01} & 24.98 & 0.879 & 5884 \\
\kraftcore & 23.28 & 24.41 & 0.859 & 1584 \\
RIFE 4.25 & 21.54 & 19.61 & 0.825 & -- \\
\kraftclean & 21.44 & 24.62 & 0.827 & 961 \\
Dense SGBM & 21.38 & 22.13 & 0.869 & -- \\
\kv, single mesh & 20.77 & 21.31 & 0.822 & 5884 \\
SIFT + ratio test & 20.33 & 20.24 & 0.797 & 873 \\
FILM & 15.80 & 12.20 & 0.741 & -- \\
Blend without warping & 15.10 & 13.13 & 0.611 & -- \\
\bottomrule
\end{tabular}
\end{table}

\begin{figure*}[t]
\centering
\begingroup
\fontfamily{formata}\fontseries{n}\fontsize{8}{9.5}\selectfont
\setlength{\tabcolsep}{4pt}
\begin{tabular}{@{}ccc@{}}
KRAFT-Clean, two layers, 14.57\,dB & LoFTR, two layers, 20.19\,dB & FILVEN, single mesh, 17.96\,dB\\
\includegraphics[height=78bp]{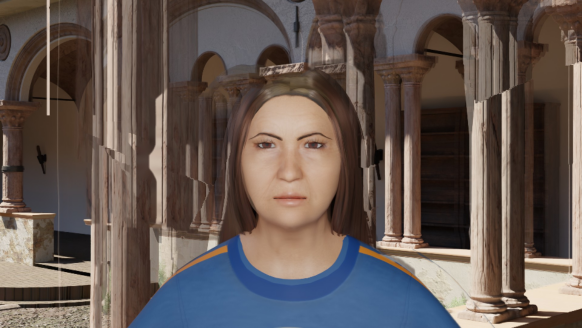} & \includegraphics[height=78bp]{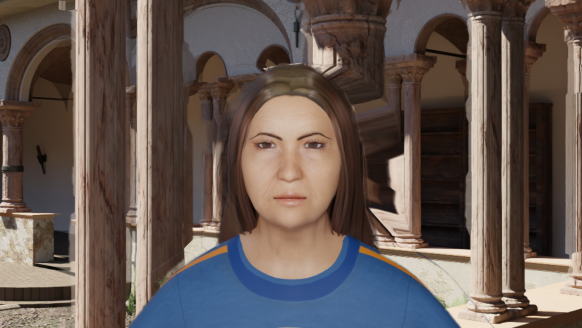} & \includegraphics[height=78bp]{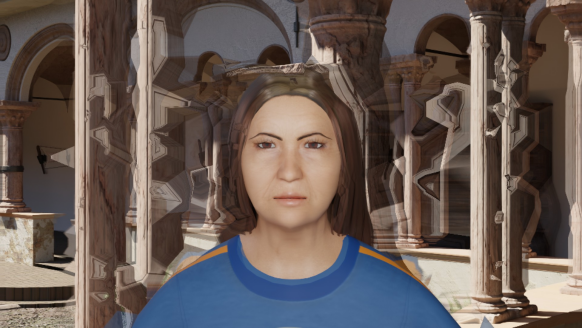}\\[4pt]
FILVEN, two layers, 22.82\,dB & RIFE 4.25, 20.53\,dB & Reference view\\
\includegraphics[height=78bp]{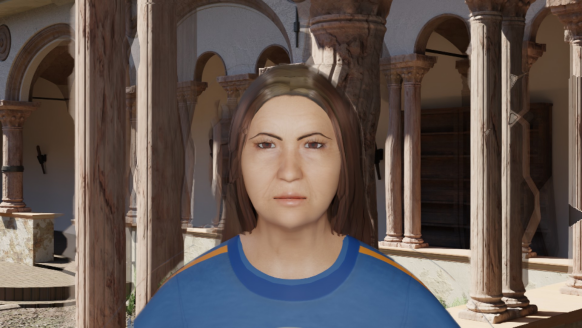} & \includegraphics[height=78bp]{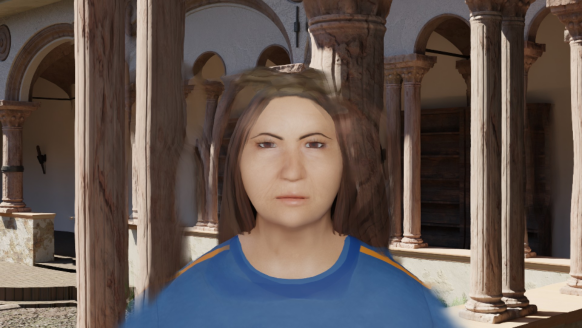} & \includegraphics[height=78bp]{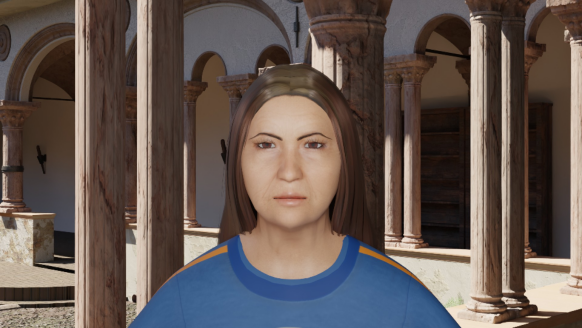}
\end{tabular}
\endgroup
\caption{Set 3, scene p10 (monastery), the scene with the largest whole-crop gain of \kv over \kraftclean. In the FILVEN images, compare the columns behind the person under single-mesh and two-layer synthesis. Intermediate-depth columns remain difficult even with two layers.}
\label{fig:example3}
\end{figure*}

All five prespecified criteria were met in the scene-level analysis. Fig.~\ref{fig:example3} shows the largest gain over \kraftclean and the remaining errors around the courtyard columns.
\begin{itemize}
\item \emph{The whole-crop gain is larger than the gain in the person region.} In the region of the person, \kv exceeds \kraftclean by only 0.36\dB ($p = 0.62$) and \kraftcore by about 0.6\dB ($p = 0.73$); LoFTR and SP+LG are about 0.3 and 1.0\dB higher (not significant). Over the whole crop the margin over \kraftcore is 0.73\dB ($p = 0.077$).
\item \emph{E2 compares means; it is not a test of equivalence.} The bootstrap 95\% interval of the difference is $[-0.98, 0.94]$\dB to LoFTR and $[-1.21, 0.79]$\dB to SP+LG. LoFTR also has the higher SSIM. The ranking depends on the scene: in the flat the learned matchers are ahead (26.8 against 25.4\dB), in the monastery \kv leads (22.6 against 21.2 and 21.5\dB). This split was examined after the run.
\item \emph{The scenes are not fully independent.} Twelve scenes share six places. With the mean of each place as the unit ($n = 6$), E3 remains significant ($p = 0.031$, the smallest value possible) and E1 does not ($p = 0.094$, better in 5 of 6).
\item \emph{Absolute quality depends on the background.} The mean was 24\dB, compared with 33--34\dB in the later development runs on sets 1 and 2 (Table~\ref{tab:ablation}). The backgrounds contain several depth layers, up to 27\,m, and two layers do not describe them. In one scene (p07) the automatic range failed again (1470\,px instead of about 420\,px), this time without a visible collapse.
\end{itemize}

\textbf{Learned interpolation.} RIFE is 2.47\dB below \kv and loses in all 12 scenes; on the person the difference is 5.37\dB. FILM stays at the level of blending without warping. The person moves by about 316\,px between the inputs, which is far from the motion these networks were trained for, so the result describes this setting and not their general ability. At 6\,cm (about 160\,px) RIFE reaches 26.58\dB against 27.28\dB for \kv.

\textbf{Strategy selection.} The rule ``two layers whenever the matches split, otherwise a single mesh'' applied two layers in all 12 scenes. It exceeded the best fixed alternative of single mesh and dense warping by 2.63\dB ($p = 0.003$), but since it never had to decide, the set confirms the two-layer synthesis and not the rule as a selector. A three-way rule that could also switch to dense warping was not confirmed ($-0.15$\dB, $p = 1.0$) and was dropped.

\subsection{A Test of the Selector on Mixed Scenes}
\label{sec:set4}
Set 3 could not test the selection rule, because layers were applied in every scene. Set 4 has 24 rendered scenes of four types, six of each, three in the flat and three in the monastery at places not used before: A, a person 1\,m from the camera with a distant background; B, a person 0.35\,m in front of a wall; C, the place of A without any person; D, the place of A with a second person 0.8\,m behind the first. A fourth fixed strategy, S3v, was added: two layers whenever the matches can be split at all, that is, with the 5\% threshold of R2 set to zero. In two scenes of type B the ``wall'' is a window, which was noticed after rendering and recorded before any method was run. Prespecified rules: G1, R2 exceeds the best fixed strategy of \{S1, S2, S3v\} by at least 0.3\dB, $p < 0.05$; G2, R2 is at most 0.5\dB below a manual choice per scene type; G3, R2 is more than 1\dB below the best fixed strategy in at most 10\% of the scenes.

\begin{figure}[t]
\centering
\includegraphics[width=\linewidth]{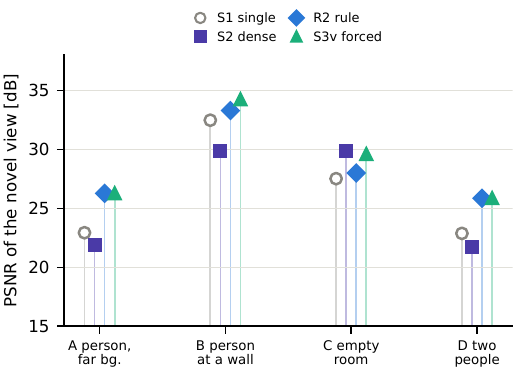}
\caption{Set 4, 12\,cm, mean PSNR per scene type (6 scenes each) for the fixed strategies S1, S2 and S3v and for the rule R2.}
\label{fig:set4}
\end{figure}

All three rules \emph{failed} (Fig.~\ref{fig:set4}). R2 reaches 28.37\dB, S3v 29.01\dB, S1 26.46\dB and S2 25.86\dB; the oracle over \{S1, S2, S3v\} reaches 29.37\dB. R2 is 0.64\dB below S3v ($p = 0.017$, better in 1 and worse in 7 scenes) and more than 1\dB below it in 6 of 24 scenes. The threshold is too strict: in three scenes of type B and five of type C, R2 kept the single mesh; in seven of these eight the forced layers were better, by up to 3.8\dB. Forced layers are at most 0.25\dB worse than a single mesh on these 24 scenes. The dense strategy S2 wins in three empty-room scenes of the flat and in one scene in front of a window. The result of the development data, where R2 was nearly equal to the oracle, did not carry over to scenes of a kind that development had not contained.

\subsection{Real Multi-Camera Scenes With People}
\label{sec:real7}
The rendered scenes lack sensor noise, lens distortion, colour differences between cameras and rectification errors. To evaluate the method under real imaging conditions, we used seven public multiview sequences downloaded from the archive of Fujii Laboratory at Nagoya University with the laboratory's permission for academic use~\cite{nagoya_data}. We evaluated the frozen method in a single run on Dog, Champagne Tower, Pantomime, Kendo, Balloons, Rena, and \emph{Akko \& Kayo}. These sequences were recorded using parallel camera arrays and depict people standing several metres from the cameras. The left and right inputs are symmetric around the true middle camera, and the step between cameras is the smallest one at which the spread of SIFT disparities reaches 6\% of the width, limited by the available cameras (the rule was fixed before any method ran). Frames 0, 50 and 100 of each sequence are averaged, so the unit is a sequence ($n = 7$). The images are used as provided; the vertical error of the rectification (90th percentile) is up to 2.5\,px. Rules: H1, layers do not lose against a single mesh; H2, \kv exceeds \kraftclean by at least 0.5\dB; H3, \kv is at most 1\dB below LoFTR and SP+LG on average; H4, R2 is at most 0.2\dB below the best fixed strategy.

\begin{figure}[t]
\centering
\includegraphics[width=\linewidth]{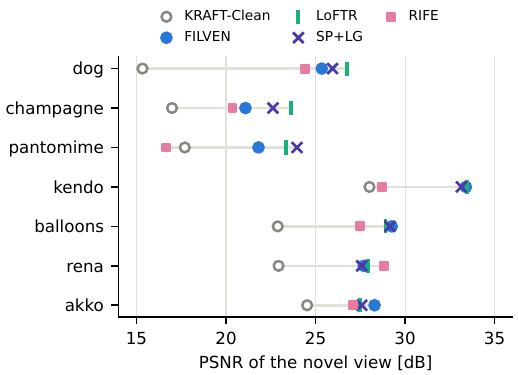}
\caption{Real sequences: PSNR per sequence with the same synthesis for every sparse matcher.}
\label{fig:real7}
\end{figure}

Table~\ref{tab:real7} and Figs.~\ref{fig:real7} and~\ref{fig:real7ex} show the result. H1 passed ($+0.53$\dB, worst sequence 0.00), but the method used two layers in only one frame from each of four sequences. In one further frame (Pantomime, frame 50, $+3.85$\dB) the matches split, one layer had fewer than 10 matches left after the outlier removal, and the method returned a single mesh built from the cleaned matches; without this frame the mean gain is 0.35\dB. H2 passed ($+5.50$\dB, better in 7 of 7, $p = 0.016$), and \kv exceeds \kraftcore by 3.55\dB (7 of 7). H3 passed ($-0.66$\dB relative to LoFTR and $-0.44$\dB relative to SP+LG). H4 failed: S3v reaches 27.55\dB, R2 26.70\dB. The forced layers would also exceed LoFTR (27.36\dB) and SP+LG (27.14\dB), but they were not the method specified for this test. On the dark scenes of Pantomime the automatic range failed again (584 and 864\,px instead of about 150\,px), and \kv dropped to 16.9 and 21.5\dB.

\begin{table}[t]
\caption{Real multi-camera scenes with people, 7 sequences, 3 frames each, PSNR in dB. Best value of each row in bold (FILVEN is R2).}
\label{tab:real7}
\centering
\footnotesize\setlength{\tabcolsep}{3pt}
\begin{tabular}{lcccccc}
\toprule
Sequence & \kv & LoFTR & SP+LG & Clean & Core & RIFE \\
\midrule
Dog & 25.35 & \textbf{26.74} & 25.95 & 15.34 & 19.50 & 24.41 \\
Champagne & 21.09 & \textbf{23.62} & 22.62 & 16.98 & 18.16 & 20.36 \\
Pantomime & 21.81 & 23.37 & \textbf{23.97} & 17.70 & 20.72 & 16.67 \\
Kendo & 33.40 & \textbf{33.45} & 33.14 & 28.01 & 23.31 & 28.70 \\
Balloons & \textbf{29.25} & 28.91 & 29.15 & 22.89 & 26.69 & 27.47 \\
Rena & 27.69 & 27.94 & 27.58 & 22.93 & 26.81 & \textbf{28.82} \\
Akko \& Kayo & \textbf{28.30} & 27.47 & 27.59 & 24.53 & 26.83 & 27.12 \\
\midrule
Mean & 26.70 & \textbf{27.36} & 27.14 & 21.20 & 23.15 & 24.79 \\
\bottomrule
\end{tabular}
\end{table}

\begin{figure*}[t]
\centering
\begingroup
\fontfamily{formata}\fontseries{n}\fontsize{8}{9.5}\selectfont
\setlength{\tabcolsep}{4pt}
\begin{tabular}{@{}lccccc@{}}
 & Reference view & FILVEN & KRAFT-Clean & LoFTR & RIFE\\[2pt]
\raisebox{19bp}{\shortstack[l]{Kendo\\Frame 0}} & \includegraphics[height=47.5bp]{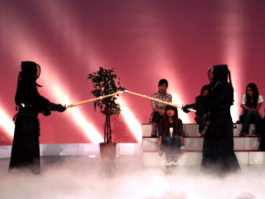} & \includegraphics[height=47.5bp]{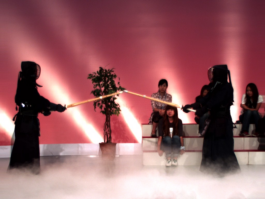} & \includegraphics[height=47.5bp]{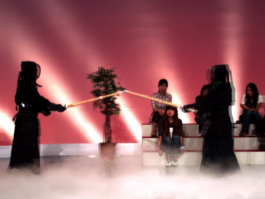} & \includegraphics[height=47.5bp]{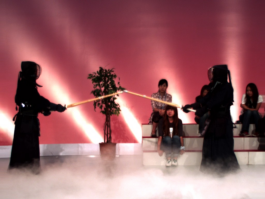} & \includegraphics[height=47.5bp]{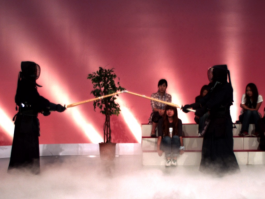}\\[-1pt]
 & & 33.37\,dB & 26.88\,dB & 33.50\,dB & 28.46\,dB\\[4pt]
\raisebox{19bp}{\shortstack[l]{Balloons\\Frame 50}} & \includegraphics[height=47.5bp]{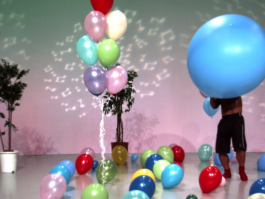} & \includegraphics[height=47.5bp]{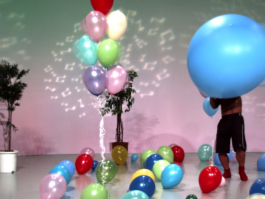} & \includegraphics[height=47.5bp]{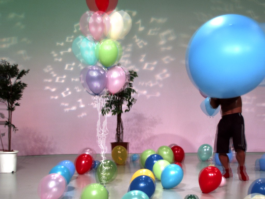} & \includegraphics[height=47.5bp]{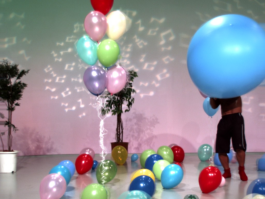} & \includegraphics[height=47.5bp]{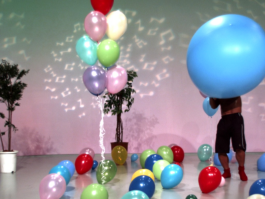}\\[-1pt]
 & & 28.69\,dB & 25.23\,dB & 28.50\,dB & 27.60\,dB\\[4pt]
\raisebox{19bp}{\shortstack[l]{Rena\\Frame 0}} & \includegraphics[height=47.5bp]{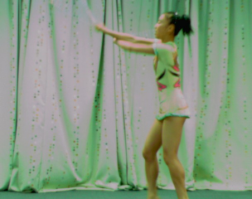} & \includegraphics[height=47.5bp]{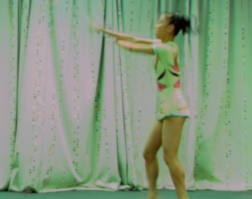} & \includegraphics[height=47.5bp]{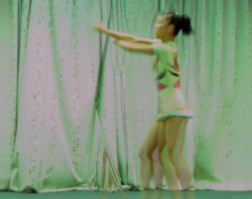} & \includegraphics[height=47.5bp]{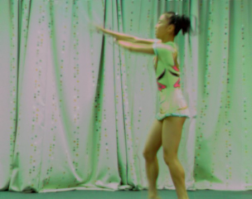} & \includegraphics[height=47.5bp]{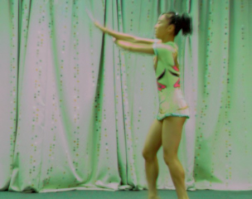}\\[-1pt]
 & & 28.51\,dB & 23.45\,dB & 28.60\,dB & 29.07\,dB
\end{tabular}
\endgroup
\caption{Midpoint views for three recorded sequences from Fujii Laboratory, Nagoya University \cite{nagoya_data}. Each score is the PSNR for the displayed frame. FILVEN uses rule R2.}
\label{fig:real7ex}
\end{figure*}

\subsection{Re-Examining the Selector on Previously Used Data}
\label{sec:r4}
After these failures we asked whether a better rule exists. On the 279 pairs used so far (development data and the used sets 3, 4 and the real sequences), the forced layers S3v reach 28.29\dB against 28.12\dB for R2, 24.89\dB for S1 and 24.52\dB for S2; the oracle of \{S1, S2, S3v\} is 28.71\dB. The difference of S3v and R2 is $+0.18$\dB ($p = 0.0001$, 36 pairs better, 17 worse). We then tried 30 rules of the form ``dense warping if an indicator exceeds a threshold, otherwise S3v'' with leave-one-group-out fitting; the best one gains 0.02\dB ($p \ge 0.26$). The headroom of 0.42\dB left to the oracle is not captured by any indicator we have. Rule R4 is therefore ``two layers whenever the matches can be split''. These are development numbers; the confirmation on new data is in Section~\ref{sec:set5}.

\subsection{Confirmation of the Simplified Rule}
\label{sec:set5}
Rule R4 was tested once on 24 new rendered scenes of the types A--D in two rooms not used before (an attic and the Sponza atrium, new people; twelve scenes per room) and on seven smooth real scenes of Middlebury 2001 and 2003 (Sawtooth, Venus, Bull, Poster, Barn1, Barn2, Cones; views 2 and 6 to view 4). All matchers use the R4 synthesis. Prespecified rules: I1, R4 exceeds the best fixed strategy of S1 and S2 by 0.5\dB ($p < 0.05$); I2, R4 exceeds R2 by 0.2\dB ($p < 0.05$); I3, R4 is more than 1\dB below S1 in at most 10\% of the scenes; I4, R4 is at most 0.5\dB below LoFTR and SP+LG on average; I5, R4 exceeds \kraftclean by 0.5\dB ($p < 0.05$); J1 and J2, on the smooth scenes R4 is at most 0.3\dB below R2 and below S1. Table~\ref{tab:set5} gives the result.

I1 passed ($+2.58$\dB over S1, $p = 0.0001$), I3 passed (2 of 24 scenes, or 8.3\%), I4 passed ($+1.03$\dB over LoFTR, not significant, and $+1.28$\dB over SP+LG, $p = 0.015$), I5 passed ($+4.94$\dB), and J1 and J2 passed. \emph{I2 failed}: R4 exceeds R2 by only 0.08\dB ($p = 0.92$; better in 3, worse in 2 scenes). The forced layers gain 1.21\dB on people near a wall (type B), lose 0.90\dB in empty rooms (type C, most of it in one attic scene, $-4.99$\dB) and change nothing on types A and D. The comparison with LoFTR uses forced layers for it too, which may hurt it in the empty rooms, so I4 does not show an advantage over LoFTR. The conclusion is therefore that the layered synthesis is worth using, and that the fixed choice of a layer threshold is not decided by our data: the stricter threshold had a lower mean on set 4 and on the real sequences, while the 0.08\dB difference on set 5 fell short of the prespecified 0.2\dB margin.

\begin{table}[t]
\caption{Set 5: mean PSNR in dB (24 rendered scenes, 12\,cm) and the smooth scenes (7, Middlebury 2001/2003). Matchers with the R4 synthesis.}
\label{tab:set5}
\centering
\begin{tabular}{lcc}
\toprule
Method & Rendered & Smooth \\
\midrule
\textbf{R4 (\kv)} & \textbf{32.13} & 32.98 \\
R2 (\kv) & 32.05 & 32.89 \\
LoFTR & 31.10 & 31.72 \\
\kraftcore & 30.97 & 31.56 \\
SP+LG & 30.85 & 31.36 \\
S1, single mesh & 29.55 & 32.90 \\
S2, dense SGBM & 27.70 & 32.41 \\
RIFE 4.25 & 27.29 & 32.16 \\
\kraftclean & 27.19 & 25.09 \\
SIFT + ratio test & 26.71 & 31.28 \\
FILM & 20.31 & \textbf{34.22} \\
\bottomrule
\end{tabular}
\end{table}

\begin{figure}[t]
\centering
\includegraphics[width=\linewidth]{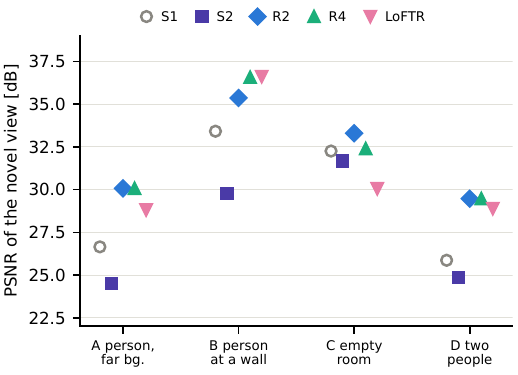}
\caption{Mean whole-crop PSNR by scene type in set 5, with six scenes per type. S1 uses one mesh, S2 uses dense warping, R2 applies the disparity-separation threshold and R4 relaxes it. LoFTR is shown with R4 synthesis.}
\label{fig:set5groups}
\end{figure}

Figure~\ref{fig:set5groups} shows why the set-wide comparison obscures the difference between people near a wall and empty rooms.

\subsection{Runtime}
\label{sec:runtime}
Table~\ref{tab:time} reports median runtimes on a desktop CPU (20 logical cores) and an RTX~4070 GPU. Matching with \kv takes 72\,ms on a CPU for the Middlebury 2006 images, which is faster than LoFTR on the GPU and 31 times faster than LoFTR on the CPU. At $1080 \times 1920$ with a wide search range it takes 561\,ms, of which 89\% is the collection of candidates in NumPy. The synthesis is the bottleneck of the current Python implementation, up to 4.6\,s for two layers at $1080 \times 1920$ pixels. The full pipeline does not run in real time at this resolution.

\begin{table}[t]
\caption{Median runtime in ms. LoFTR, SGBM and RAFT ran at half resolution on the large images.}
\label{tab:time}
\centering
\footnotesize\setlength{\tabcolsep}{2.5pt}
\begin{tabular}{lcc}
\toprule
Step & $626 \times 555$ & $1080 \times 1920$ \\
\midrule
\kv matching (CPU) & 72 & 561 \\
\kraftclean (CPU, with two SGBM maps) & 196 & 1277 \\
SIFT + ratio test (CPU) & 75 & 352 \\
SP+LG (GPU) & 44 & 141 \\
LoFTR (GPU) & 117 & 167 \\
LoFTR (CPU) & 2249 & 3357 \\
Synthesis, single mesh (CPU) & 241 & 840 \\
Synthesis, two layers (CPU) & -- & 4617 \\
\bottomrule
\end{tabular}
\end{table}

\section{Discussion}
\label{sec:discussion}
\subsection{Performance Across Evaluation Sets}
Table~\ref{tab:allrules} lists every prespecified criterion of the final phase, in which the code was frozen. The findings below distinguish the cohorts and the rules tested in each.

\begin{figure}[t]
\centering
\includegraphics[width=\linewidth]{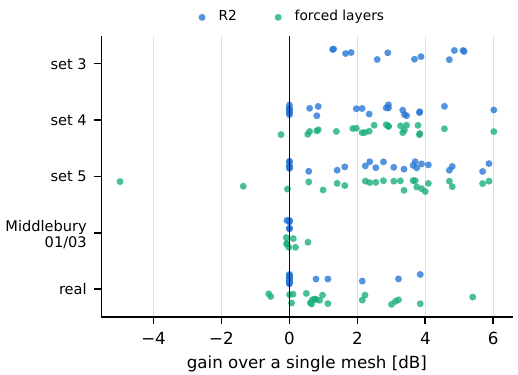}
\caption{Change in whole-crop PSNR relative to a single mesh. Each marker represents one rendered or Middlebury scene, or one frame from a recorded sequence. R2 uses the prespecified disparity threshold. Forced layers were evaluated on the other four cohorts.}
\label{fig:safety}
\end{figure}

\textbf{Observed losses with the conservative layer rule.} Fig.~\ref{fig:safety} shows the gain of the layered result over the single mesh for 88 observations: 12, 24 and 24 rendered scenes in sets 3--5, seven Middlebury scenes, and 21 frames from seven recorded sequences. This retrospective comparison includes frames from the same sequence and scenes sharing a camera placement. With the prespecified rule R2, the largest observed loss was less than 0.08\dB and the largest gain was about 6.0\dB. With forced layers the mean is higher on all four sets on which both were run (by 0.64, 0.08, 0.09 and 0.85\dB), but single scenes lose up to 5.0\dB. The two differ only where the matches do not split clearly: forced layers gain on people close to a wall (type B, 0.96 and 1.2\dB on sets 4 and 5), are equal on types A and D, and on empty rooms (type C) gain 1.6\dB on set 4 and lose 0.9\dB on set 5. We retain R2 as the primary rule because it was specified in advance and had the smaller observed worst-case loss. This worst-case comparison was specified after the tests.

\textbf{Comparisons with \kraftclean by cohort.} Including the earlier phases, with two exceptions (the PEOPLE images with a single mesh, where their means differed by less than 0.1\dB, and set 2 with an earlier version, Section~\ref{sec:failure}), the margin is 8.5\dB (Middlebury 2006), 5.8 and 5.3\dB (Stanford), 2.6\dB (set 3), 4.9\dB (set 5, forced layers), 7.9\dB (Middlebury 2001 and 2003, forced layers) and 5.5\dB (real sequences). Against \kraftcore, the variant of the original without the filters that remove most matches, it is 4.2, 4.3 and 3.9, 0.7, 1.2, 1.4 and 3.6\dB. On set 3 the difference to \kraftcore is not significant, and in the region of the person no difference to the original was significant.

\textbf{Precision on the person at 12\,cm.} On all four rendered sets with exact depth the share of matches within 3\,px is 94.0, 89.7, 94.1 and 96.0\% for \kv against 85.0, 86.6, 88.8 and 88.6\% for LoFTR. (The numbers for set 5 come from the twelve scenes of types A and D, in which the person is separated from the background by depth.)

\begin{table*}[t]
\caption{Prespecified criteria of the final phase (frozen code) and their outcome. Full wording in Sections~\ref{sec:final}, \ref{sec:set4}, \ref{sec:real7} and \ref{sec:set5}.}
\label{tab:allrules}
\centering
\footnotesize
\begin{tabular}{>{\raggedright\arraybackslash}p{2.6cm}>{\raggedright\arraybackslash}p{6.6cm}>{\raggedright\arraybackslash}p{6.4cm}}
\toprule
Data & Passed & Failed \\
\midrule
Set 3, 12 scenes & E1 \kv $>$ \kraftclean; E2 within the specified mean-loss margin; E3 layers $>$ single mesh; E4 precision on the person; E5 no collapse; F1, F2 (trivially, always layers) & F3 three-way rule R3 better than R2 \\
Set 4, 24 mixed scenes & -- & G1 R2 $>$ best fixed strategy; G2 R2 close to a manual choice per type; G3 R2 rarely far below the best fixed strategy \\
Real, 7 sequences & H1 layers do not lose; H2 \kv $>$ \kraftclean; H3 at most 1\dB below LoFTR and SP+LG & H4 R2 close to the best fixed strategy \\
Set 5, 24 mixed scenes & I1 R4 $>$ S1 and S2; I3 loss $>1$\dB in 2/24; I4 within the mean-loss margin; I5 R4 $>$ \kraftclean & I2 R4 $>$ R2 \\
Middlebury 2001/2003, 7 & J1, J2 within 0.3\dB of R2 and S1 & -- \\
\bottomrule
\end{tabular}
\end{table*}

\subsection{Match Precision and View Quality}
On Middlebury 2006 SIFT has 93.8\% precision and one of the worst views; on set 3 \kv has the highest precision on the person at every baseline yet LoFTR has a higher mean whole-crop PSNR at all four separations, including a 0.02\dB difference at 12\,cm. The results do not single out one reason. Coverage is one candidate: LoFTR returns more correct matches on the person of set 3 (1235 against 1111) with a lower precision. Visibility is another: on set 3 at 12\,cm, 16\% of the evaluation crop is seen by only one of the two cameras, and there the mask decides which input is used, not the position of a match. We did not separate these effects.

\subsection{Occlusion Budget}
Table~\ref{tab:occl} gives, for set 3 and from the exact depth, the share of the evaluation crop that is visible in only one input view and in none. The share seen by one camera grows from 9\% at 6\,cm to 46\% at 48\,cm; the mean share seen by neither input reaches 4.0\% at 48\,cm (up to 8\% in the courtyard). Almost every pixel of the novel view is thus visible in at least one input even at 48\,cm. This visibility count measures the area requiring inpainting. It does not apportion the PSNR loss among inpainting, disparity, mask errors and changes in appearance.

\begin{table}[t]
\caption{Share of the evaluation crop of set 3 that is hidden, from exact depth (mean over 12 scenes, in brackets the mean of the six flat scenes).}
\label{tab:occl}
\centering
\begin{tabular}{lcc}
\toprule
Baseline & One input only & No input \\
\midrule
6\,cm & 9.0\% (6.9) & 0.3\% (0.0) \\
12\,cm & 15.9\% (13.7) & 1.2\% (0.1) \\
24\,cm & 28.7\% (27.4) & 2.5\% (0.1) \\
48\,cm & 46.3\% (44.0) & 4.0\% (1.4) \\
\bottomrule
\end{tabular}
\end{table}

\subsection{Failures of the Disparity Range Estimate}
The column test of Section~\ref{sec:range} did not remove every failure. On set 3 the estimated range exceeds 1.6 times the true disparity of the person in 1 of 12 scenes at 12\,cm (p07), 4 of 12 at 6\,cm, 2 of 12 at 24\,cm, and none at 48\,cm; it was never too small. Both rooms are affected (p00 and p08 in the flat, p07, p10 and p11 in the courtyard). We did not examine the cause in each case; clusters of false coarse matches that cover more than one image column would pass the column test. On set 4 no range exceeded 520\,px, on set 5 one did (558\,px). On two of the three Pantomime frames, which have a nearly black background, the estimated ranges were 584 and 864\,px rather than approximately 150\,px. The two PSNR values were 16.9 and 21.5\dB. A range that is too large is not always harmful: in p07 \kv is still the best sparse method of its scene. On set 2 it was harmful because the false cluster was taken for a layer.

\subsection{Automatic Versus Manual Choice}
Can a system choose its synthesis strategy from the quality of the input? Our answer has three parts. The choice between one mesh and layers can be made from disparities already computed for matching. The largest loss relative to a single mesh was below 0.08\dB across the 88 observations. The choice between layers and dense warping, the only one that would gain noticeably on our data (0.4\dB on average to the oracle, up to 7\dB in single scenes with repetitive structure), was not reliably predicted by the 22 indicators tested here. And a learned selector did not beat a single threshold with 186 training pairs from five groups. A selector trained on many more scenes may do better; our data neither support nor exclude it.

\subsection{Reproducibility}
The following prefixes of the 256-bit Secure Hash Algorithm (SHA-256) digests identify the reference implementation.
\begin{center}
\fontseries{m}\selectfont\begin{tabular}{@{}ll@{}}
\texttt{kraft\_v2.py} & \texttt{FE34107A0727C655}\\
\texttt{layered.py} & \texttt{FA91F30068CBE670}
\end{tabular}
\end{center}
Table~\ref{tab:data} identifies the public datasets and the role of each cohort. The rendered experiments used deterministic placements and seeds. The implementation, dated research log, per-scene evaluation files and rendering scripts are not distributed with this manuscript. The Sponza scene contributes numerical results only.

\section{Limitations}
\label{sec:limitations}
\textbf{Repetitive patterns along the scanline.} When the period of a pattern is larger than the $9 \times 9$ patch and smaller than the search range, a match can lock onto the wrong period, and its neighbours make the same error, so the support test does not help. This affects the Laundry scene of Middlebury 2005 (20.3\dB against 28.7\dB for dense SGBM) and the striped clothing in set 2 (16--20\dB on the person). A ratio test and a two-level cascade that resolves ambiguous points from unambiguous anchors were tried in eight variants without gain.

\textbf{Camera separation.} On set 3, mean whole-crop PSNR fell from 27.28\dB at 6\,cm to 16.53\dB at 48\,cm (Table~\ref{tab:set3b}). These results apply to the camera settings, subject distances and backgrounds tested. A usable separation for a telepresence system would also require a perceptual quality criterion.

\textbf{Two layers only.} The layered model assumes one foreground in front of one background. Scenes with several depth layers are handled by the single mesh or by a split that does not correspond to objects; the low absolute PSNR on set 3 is consistent with this limit.

\textbf{Independence of the data.} The public datasets were used for development or confirmation, and rendered sets 1 and 2 come from one room. Set 3 comes from two other rooms but uses the same camera rig and the same family of human models, and its 12 scenes share six places. The real sequences of Section~\ref{sec:real7} are stage scenes recorded several metres from the camera, not telepresence captures, and their disparities are moderate.

\textbf{Implementation.} The timings describe the Python reference implementation on the reported hardware (Section~\ref{sec:runtime}).

\section{Future Work}
\label{sec:future}
The current Python implementation spends 89\% of its matching time at $1080 \times 1920$ pixels collecting candidates. A C++ port could parallelise the scanline search and patch scoring. Its matches and rendered views should first be checked against the reference implementation before measuring end-to-end video throughput. Reusing the previous frame's disparity range, layer assignment and mask may improve both speed and temporal stability.

A direct test of the intended application would record a seated person between cameras placed around a monitor, with a central camera providing the reference. Frame-wise image quality should be complemented by temporal consistency and perceived gaze. Repetitive patterns motivate adaptive patch sizes or an ordering constraint along each scanline. Additional disparity layers and off-centre target views would test how much the two-layer midpoint model limits reconstruction. A larger selector study could compare these choices with dense stereo \cite{lipson2021raftstereo,xu2023igev,wen2025foundationstereo} and two-view Gaussian splatting \cite{charatan2024pixelsplat,chen2024mvsplat} under a common timing protocol.

\section{Conclusion}
\label{sec:conclusion}
FILVEN estimates correspondences on rectified stereo pairs and uses their disparity structure to synthesise a midpoint view on a CPU. On set 3 at 12\,cm, two layers improved mean PSNR by 3.24\dB over a single mesh with the same matches. The gain over \kraftclean was 2.57\dB across 12 scenes, but the paired test no longer met the 0.05 threshold when the six shared placements were the units of analysis. On seven recorded sequences, FILVEN exceeded \kraftclean on every sequence, by 5.50\dB on average, while LoFTR retained a 0.66\dB mean advantage. The earlier failure on set 2 and the failed selector tests identify two practical limits: repetitive texture can inflate the disparity range, and sparse disparities alone did not reliably identify the best rendering strategy. Full-resolution layered synthesis remains too slow for live video in the current Python implementation. A seated telepresence capture with a measured middle view would test whether the improvements carry over to the intended setting.

\pdfbookmark[1]{Acknowledgment}{acknowledgment}
\section*{Acknowledgment}

The authors used OpenAI Codex and Anthropic Claude to help implement and debug the software, run the experiments, prepare diagrams and the plots, and edit the manuscript. The authors designed the method and experiments and take full responsibility for the manuscript and results.

\IEEEtriggeratref{61}

\clearpage
\pdfbookmark[1]{Author biographies}{biographies}
\raggedbottom
\makeatletter\def\@IEEEBIOskipN{10pt}\makeatother
\noindent\begin{minipage}{\columnwidth}\phantomsection
\begin{IEEEbiography}[{\includegraphics[width=1in,height=1.25in,keepaspectratio]{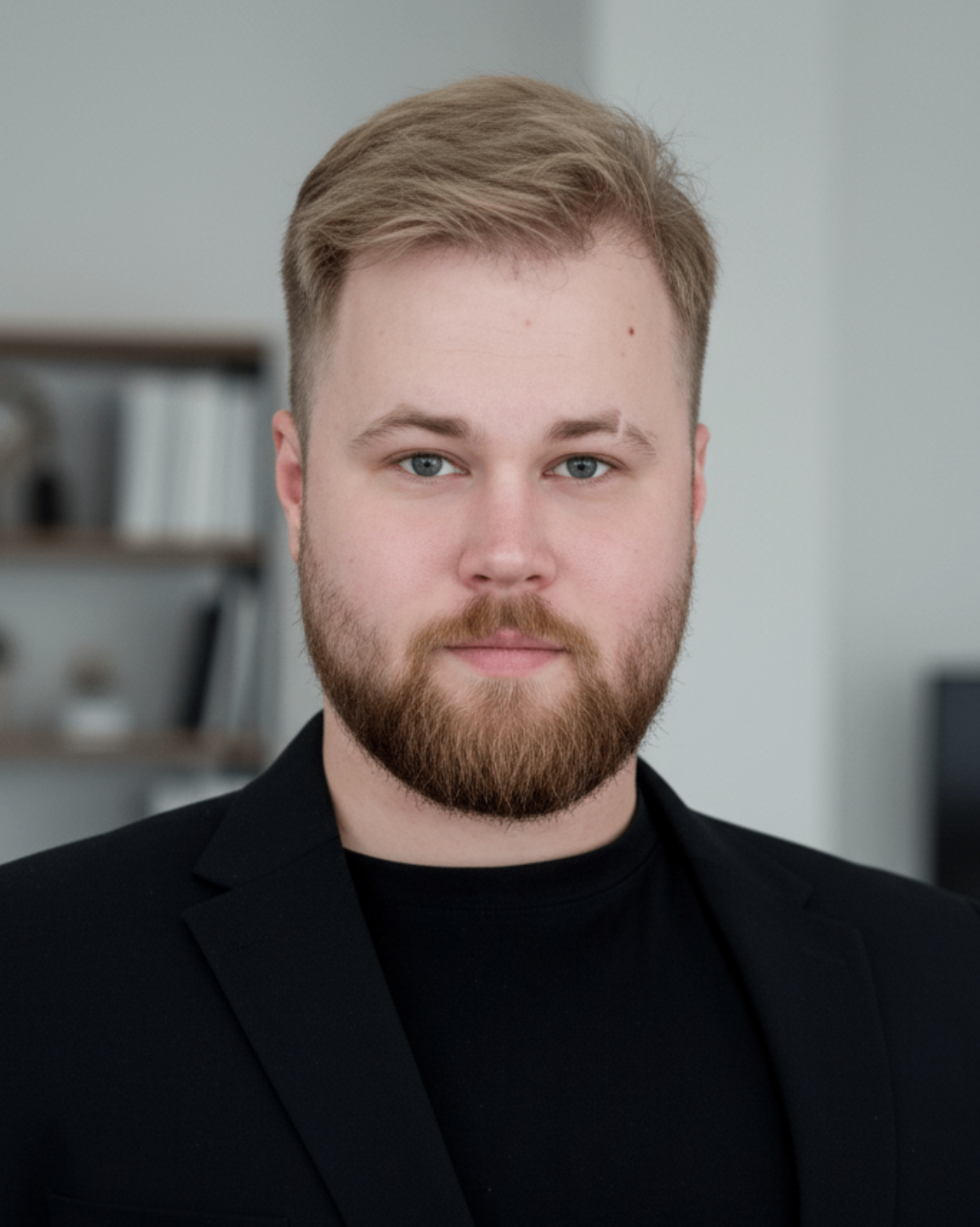}}]{Jaroslav Venjarski} received the M.S. and Ph.D. degrees in telecommunications from the Slovak University of Technology in Bratislava, Slovakia, in 2021 and 2026, respectively. He is a Research Assistant with its Institute of Multimedia Information and Communication Technologies. His research interests include feature matching, 3-D reconstruction and novel view synthesis from a limited number of cameras for immersive telepresence.
\end{IEEEbiography}
\end{minipage}\par\vspace{16pt}

\noindent\begin{minipage}{\columnwidth}\phantomsection
\begin{IEEEbiography}[{\includegraphics[width=1in,height=1.25in,clip,keepaspectratio]{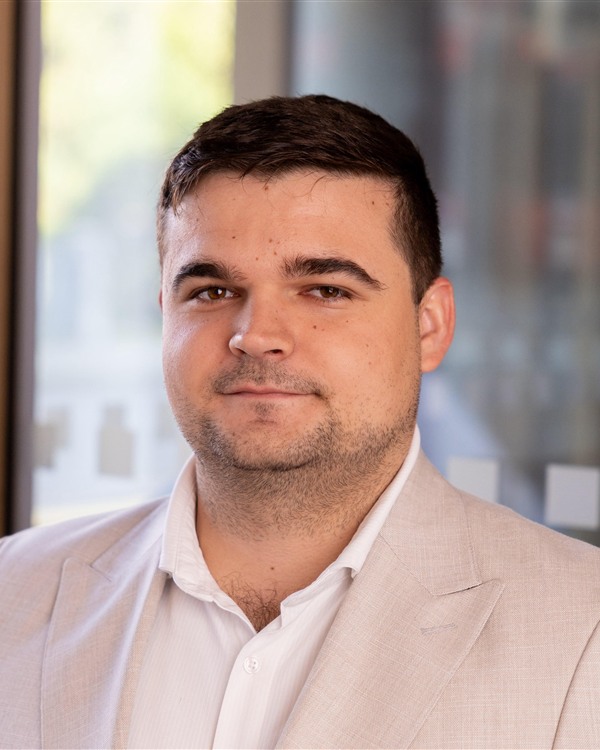}}]{Richard Fil\'{a}k} received the B.S. degree in multimedia information and communication technologies from the Slovak University of Technology in Bratislava, Slovakia, in 2025, where he is currently pursuing the M.S. degree in the same field at the Faculty of Electrical Engineering and Information Technology. His research interests include stereo matching, novel view synthesis and image-based rendering for real-time immersive telepresence.
\end{IEEEbiography}
\end{minipage}\par\vspace{16pt}

\noindent\begin{minipage}{\columnwidth}\phantomsection
\begin{IEEEbiography}[{\includegraphics[width=1in,height=1.25in,keepaspectratio]{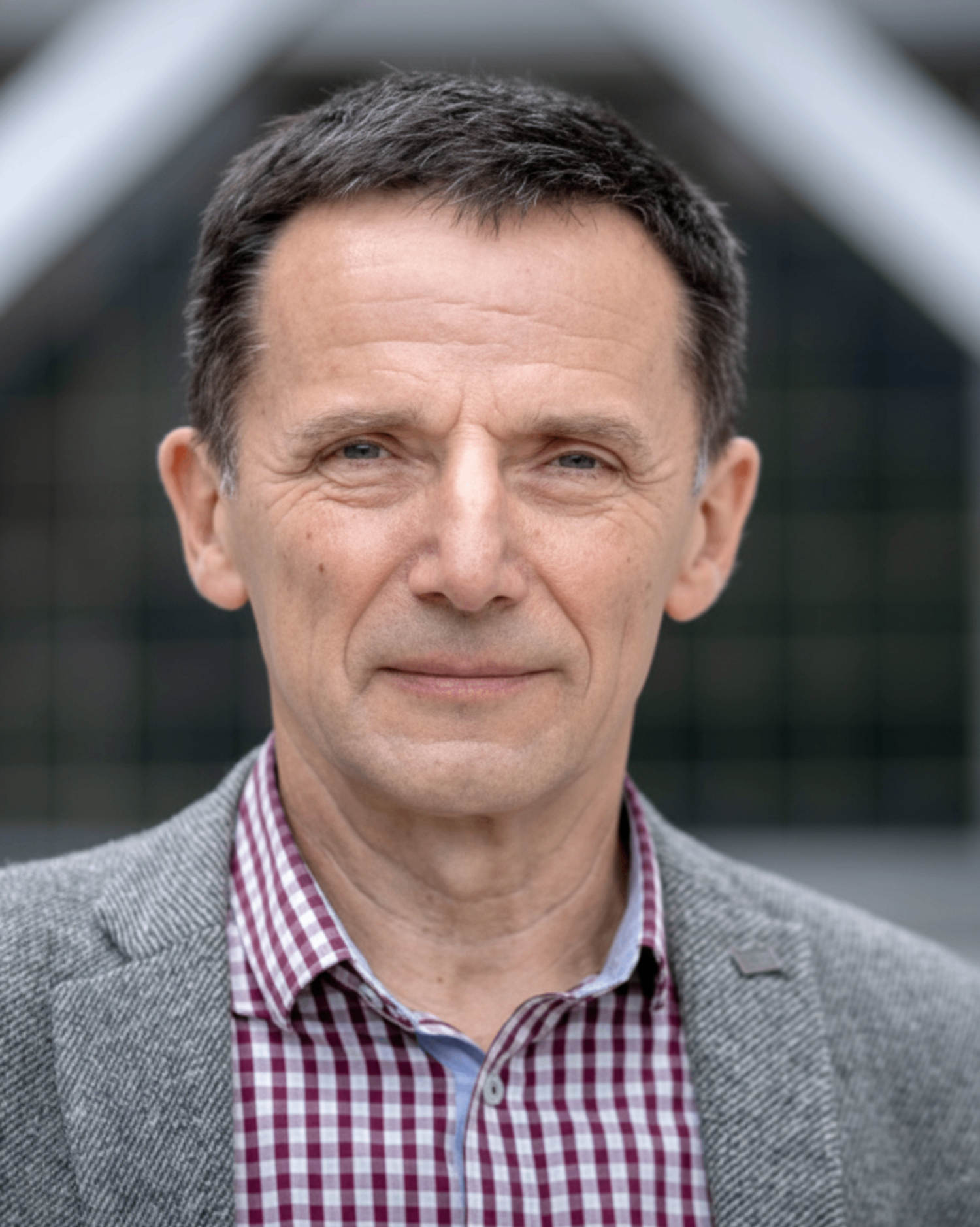}}]{Gregor Rozinaj} is a telecommunications and multimedia researcher at the Slovak University of Technology in Bratislava, Slovakia, and the founder of the Multimedia Communications Laboratory. His research interests include signal processing, computer vision, telepresence and machine learning. He has also worked on algorithms and systems at Alcatel SEL and the University of Stuttgart, Germany.
\end{IEEEbiography}
\end{minipage}\par\vspace{16pt}

\newpage
\noindent\begin{minipage}{\columnwidth}\phantomsection
\begin{IEEEbiography}[{\includegraphics[width=1in,height=1.25in,keepaspectratio]{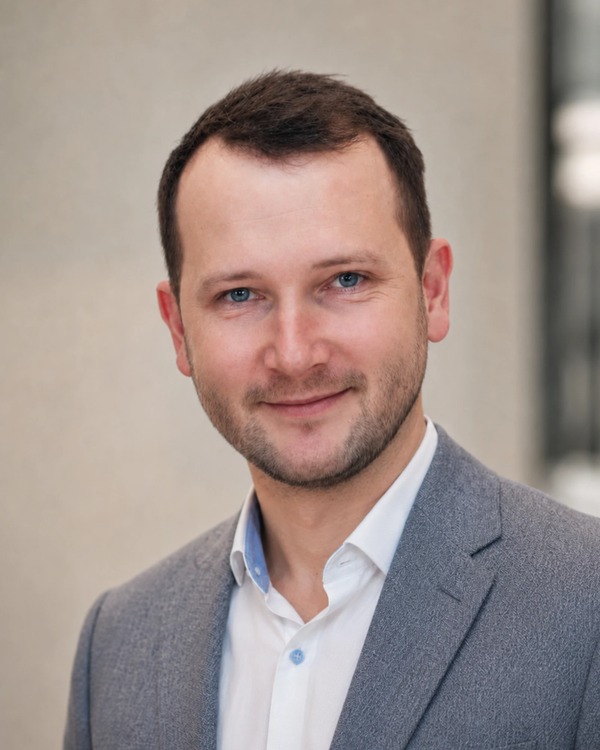}}]{Marek Van\v{c}o} received the M.S. and Ph.D. degrees in telecommunications from the Slovak University of Technology in Bratislava, Slovakia, in 2011 and 2017, respectively. He is a researcher with its Institute of Multimedia Information and Communication Technologies. His research focuses on machine learning, large language models and artificial intelligence for \mbox{multimedia processing}.
\end{IEEEbiography}

\end{minipage}\par\vspace{16pt}

\noindent\begin{minipage}{\columnwidth}\phantomsection
\begin{IEEEbiography}[{\includegraphics[width=1in,height=1.25in,keepaspectratio]{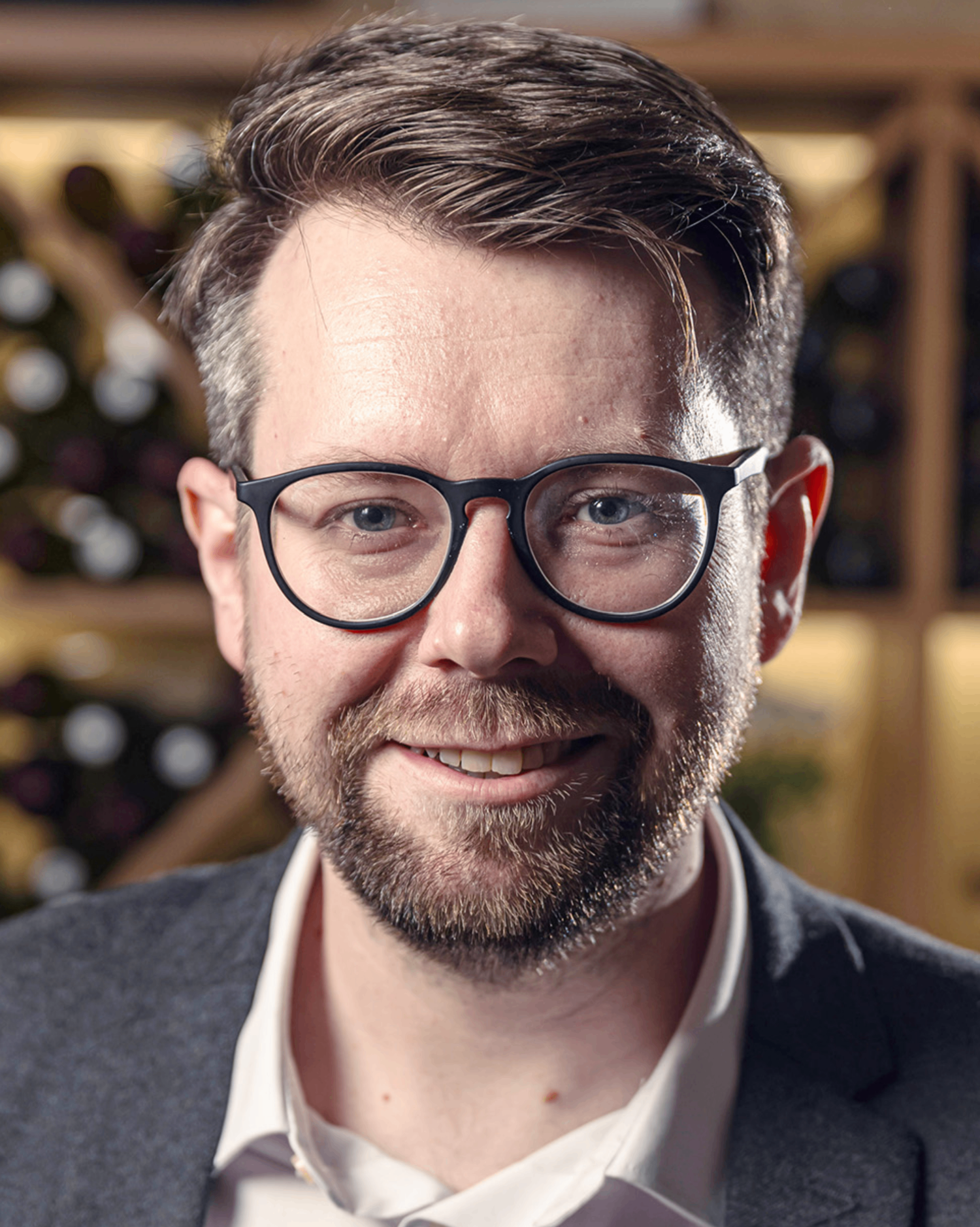}}]{Ivan Min\'{a}rik}
received the B.S. and M.S. degrees in telecommunications from the Slovak University of Technology in Bratislava, Slovakia, in 2009 and 2011, respectively. His work includes audio and video processing, multimedia compression and spatial imaging. His research interests include photogrammetry, structure from motion, three-dimensional modeling and human--computer interaction for multimedia systems.
\end{IEEEbiography}
\end{minipage}\par\vspace{16pt}

\EOD
\end{document}